\documentclass[11pt]{article}

\usepackage[preprint]{acl}
\usepackage{times}
\usepackage{latexsym}
\usepackage[T1]{fontenc}
\usepackage[utf8]{inputenc}
\usepackage{microtype}
\usepackage{inconsolata}
\usepackage{amsmath,amssymb}
\usepackage{booktabs}
\usepackage{graphicx}
\usepackage{multirow}
\usepackage{array}
\usepackage{tabularx}

\newcommand{\benchmarkname}{Complex-UIG}
\newcommand{\methodname}{\textsc{SPA-UI}}
\newcommand{\yes}{\checkmark}
\newcommand{\no}{--}
\newcommand{\rev}[1]{#1}

\title{Selective Privileged Alignment for Faithful UI Generation}
\author{
  Xingyun Hong$^{1,2}$, Bing Xu$^{3}$, Zhipeng Xu$^{4}$, Yu Zhang$^{2}$, \\
  \textbf{Hao Wu$^{4}$, Yongheng Zhang$^{4}$, Xiongnan Jin$^{1}$\thanks{\;\;Corresponding author.}} \\[4pt]
  $^{1}$School of Artificial Intelligence, Shenzhen University \\
  $^{2}$Hangzhou Research and Development Center, China Mobile \\
  $^{3}$Zhejiang University \quad
  $^{4}$Tsinghua University \\
  \texttt{hongxingyun@cmhi.chinamobile.com}
}

\begin{document}
\maketitle

\begin{abstract}
UI generation enables models to organize information into interfaces tailored to user requests. However, a renderable interface can still violate a request through errors in entity selection, ordering, computation, or binding facts to the right components. We introduce \methodname{} (Selective Privileged Alignment for User Interface Generation), which combines verifiable outcome rewards with selective privileged distillation to improve request fulfillment without prescribing fixed layouts. Token-level supervision from a frozen teacher with access to training-only semantic answers is weighted by teacher confidence and privileged gain. To evaluate this capability across layouts, we introduce \benchmarkname{}, comprising 480 tasks with real tool results as input contexts. Each task is paired with a layout-independent semantic answer, and format-specific checks distinguish representation validity from task correctness. \methodname{} raises the Strict accuracy of Qwen3-14B from 12.3\% to 39.8\% on A2UI and from 15.2\% to 40.8\% on HTML without collapsing to a small set of interface structures. Ablations support selective supervision, and token-level analysis shows that high-gain positions are enriched in semantic content and bindings. Code and data are available at \url{https://github.com/sherryhongxy/spa-ui-code}.
\end{abstract}

\section{Introduction}
\label{sec:introduction}

\begin{figure}[t]
    \centering
    \includegraphics[width=\columnwidth]{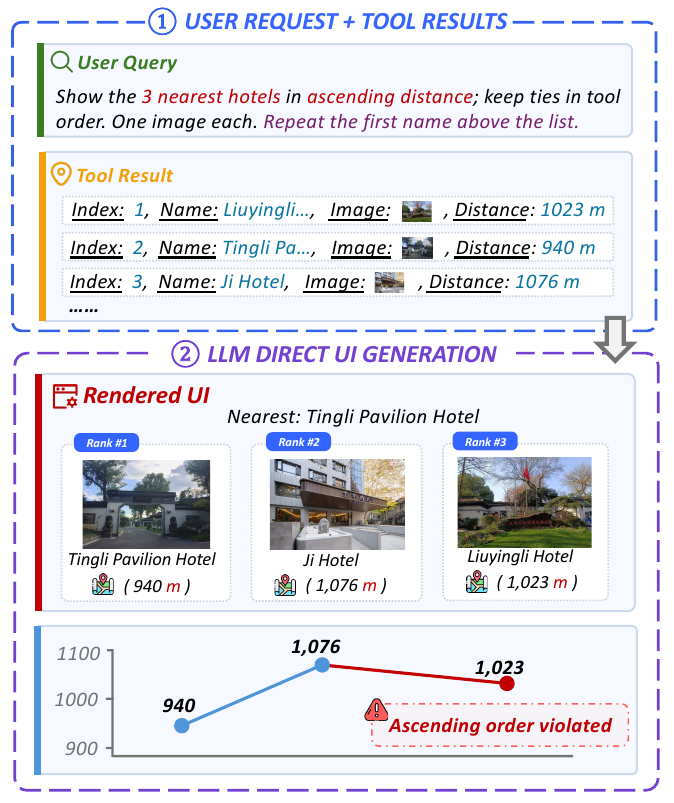}
    \caption{Example of a renderable interface that can still violate the requested semantic constraints.}
    \label{fig:motivating-example}
\end{figure}

Large Language Models (LLMs) have evolved from standalone text generators into interactive agents capable of invoking external tools to access up-to-date, specialized, or environment-specific information~\citep{yao2023react,wu2023autogen,lu2025toolsandbox,alazraki2025meta}.
Such tool-augmented systems can retrieve information beyond the parametric knowledge of models~\citep{luo2025selftraining}, including nearby restaurants, weather conditions, and scholarly records, and subsequently process and present the returned information to satisfy user requests~\citep{shen2023hugginggpt,patil2024gorilla}.
Most existing systems communicate these results through plain-text responses~\citep{chen2026generativeinterfaces,leviathan2026generativeui,kong2026macaron}.
While effective for many conversational scenarios, linear text responses provide limited support for representing complex information structures, making it difficult to preserve relationships among multiple entities, compare attributes across items, or expose task-relevant organization~\citep{card1999readings,heer2012interactive,cao2025generative}.

Recent advances in Generative User Interfaces (GenUI) have explored how LLMs can transform information into structured visual interfaces~\citep{yuan2026towards,wu2024uicoder}, enabling the generation of task-specific cards, tables, summaries, and other interface components~\citep{lu2023ui,peng2026evogenuibench,zhang2026wordswidgets}.
These approaches allow LLMs to dynamically organize information according to a user request and its context, providing a promising alternative to text-based responses~\citep{jiang2023graphologue,zhao2025leva,cai2024lowcode}.
Existing studies evaluate complementary aspects of generated interfaces, including visual quality, implementation correctness, interactive functionality, and consistency with stated requirements~\citep{si2024design2code,wu2024uicoder,yun2024web2code,lu2025webgenbench}. 
However, visually plausible and technically valid interfaces may still violate user requests. As Figure~\ref{fig:motivating-example} shows, a user requests three nearest hotels in ascending order of distance, with the nearest hotel's name repeated above the list. Although the model correctly selects the places and identifies the nearest one, it fails to preserve their ordering. This illustrates that identifying relevant information does not guarantee faithful organization and presentation. Hence, \textbf{a critical challenge remains in GenUI}: how to ensure generated interfaces faithfully fulfill user requests without sacrificing structural flexibility.

One straightforward approach is to optimize UI generation with reinforcement learning using verifiable outcome rewards, which assess task correctness without fixed layouts. However, sequence-level feedback offers limited guidance on where semantic errors arise. An alternative is token-level distillation, which provides finer-grained supervision through teacher predictions. Yet, uniform supervision may dilute signals for critical semantic decisions amid structural and styling tokens. Moreover, teacher predictions vary in reliability and sensitivity to the correct answer, complicating identification of positions requiring targeted supervision.

To address these limitations, we propose \textbf{S}elective \textbf{P}rivileged \textbf{A}lignment for \textbf{U}ser \textbf{I}nterface Generation (\methodname{}), which combines verifiable outcome rewards with selective privileged distillation. The rewards score whether an interface conveys the correct semantic answer, so different layout expressing it receives the same credit. For token-level guidance, a frozen teacher that additionally observes this answer scores the student's own outputs, with supervision concentrated on tokens where the teacher is confident and the answer changes its prediction.
To evaluate \methodname{}, we introduce \benchmarkname{}, a benchmark comprising 480 user interface generation tasks that cover entity selection and ordering, cross-region copying, relational reasoning, and aggregation. Each task specifies the required semantic answer without prescribing a reference interface, allowing us to assess correctness across diverse layouts. Our main contributions are summarized as follows:
\begin{itemize}
    \item We propose \methodname{}, combining outcome optimization with confidence- and oracle-sensitivity-weighted privileged supervision to improve semantic fidelity in UI generation.

    \item We introduce \benchmarkname{}, a benchmark of 480 tasks with layout-independent semantic answers for evaluating correctness across diverse A2UI and HTML interfaces.

    \item Experiments show that \methodname{} improves task correctness without structural collapse and generalizes to unseen tool families. Further analyses support the effectiveness of our selective supervision strategy.
\end{itemize}

\section{Related Work}
\label{sec:related-work}
\paragraph{Generative User Interfaces.}
Automatic UI generation aims to construct interfaces that present information for user needs. Early systems generate interfaces from predefined inputs: SUPPLE searches for the widget layout that best fits a given device~\citep{gajos2004supple}, Scout enumerates layouts satisfying designer-specified rules~\citep{swearngin2020scout}, and pix2code translates screenshots into code~\citep{beltramelli2017pix2code}. However, these methods assume that content to display is given in advance and decide how to arrange or reproduce it. 

Benefiting from LLMs, recent work generates interfaces directly from natural-language requests, guided by UI grammars or task-driven data models~\citep{lu2023ui,cao2025generative}, and conversational systems answer queries with interactive diagrams, visualizations, pages, or widgets instead of plain text~\citep{jiang2023graphologue,vaithilingam2024dynavis,chen2026generativeinterfaces,leviathan2026generativeui}. 

Accordingly, evaluation has moved from visual similarity to reference screenshots~\citep{si2024design2code,yun2024web2code} toward requested functionality~\citep{lu2025webgenbench} and consistency with external state across turns~\citep{peng2026evogenuibench}. Nevertheless, these benchmarks do not verify whether the displayed content correctly reflects the operations specified by the request, such as selecting, ordering, and computing over entities.

\paragraph{Training UI Generation Models.}
To improve generation quality, prior work fine-tunes LLMs with compiler and visual feedback~\citep{wu2024uicoder}, unified UI understanding and generation~\citep{yang2025uiug}, or designer feedback~\citep{wu2025designerfeedback}. Further efforts apply reinforcement learning with rewards from code execution, visual judges, or interaction tests~\citep{lu2025webgenagent,jiang2026webgenr1,li2025relook,chen2026webgrader}, and Macaron-A2UI trains models to select components and follow the output protocol~\citep{kong2026macaron}. However, these rewards target whether an interface runs, looks right, or behaves as intended, rather than whether its content fulfills the request. 

On-policy distillation provides denser token-level supervision on student-sampled outputs~\citep{agarwal2024onpolicy}, and a teacher given privileged information, such as verified solutions, can supply supervision for LLM reasoning~\citep{vapnik2009privileged,zhao2026selfdistilled}. Yet these methods supervise tokens uniformly or reweight them only by teacher uncertainty~\citep{jin2026entropy}, whereas most tokens in a UI are markup and styling unaffected by the semantic answer. In contrast, \methodname{} rewards content correctness without fixing the layout and concentrates distillation on tokens where the teacher is confident and the semantic answer changes its prediction.

\section{Preliminaries}
\label{sec:task}
Given a user request $q$, a context $T$, and an output contract $C$, the goal of UI generation is to produce an interface $y$ that fulfills the request. Here, $q$ specifies the user's requirements, $T$ supplies the context needed to fulfill them, and $C$ specifies the target UI representation. A model $\pi_\theta$ generates $y$ autoregressively from the input $x=(q,T,C)$:
\begin{equation}
\pi_\theta(y\mid x)=\prod_{t=1}^{|y|}\pi_\theta(y_t\mid x,y_{<t}),
\label{eq:task-generation}
\end{equation}
where $y_t$ is the $t$-th token and $y_{<t}$ is its prefix.

Fulfilling $q$ often requires operating on $T$ rather than copying it, such as selecting, reordering, relating, or aggregating entities. We denote the resulting semantic answer as:
\begin{equation}
z^\star=\mathcal E(q,T),
\label{eq:task-semantics}
\end{equation}
where $\mathcal E$ executes the operations specified by $q$ over $T$. In Figure~\ref{fig:motivating-example}, $z^\star$ contains the three nearest hotels with their distances in ascending order, and the nearest hotel's name for the summary above the list. Thus, $z^\star$ specifies what the interface must convey, but not how it is laid out.

An interface is correct if it satisfies the contract and conveys $z^\star$:
\begin{equation}
V(y;x,z^\star)=\mathbf 1[y\models C]\cdot\mathbf 1[y\vdash z^\star],
\label{eq:task-correctness}
\end{equation}
where $y\models C$ denotes format validity, and $y\vdash z^\star$ denotes that every entity, fact, and derived value in $z^\star$ appears in the required order and is attached to the correct entity or region. Since $C$ constrains the representation format and $z^\star$ constrains the content, neither prescribes a specific layout; a card layout and a table can therefore be equally correct. Our goal is to learn a policy that maximizes the expected correctness of its generated interfaces:
\begin{equation}
\mathcal J(\theta)=\mathbb E_{y\sim\pi_\theta(\cdot\mid x)}\big[V(y;x,z^\star)\big],
\label{eq:task-objective}
\end{equation}
without prescribing a unique target interface for each request.

\section{Methodology}
\label{sec:method}
Building on the task formulation in Section~\ref{sec:task}, we first present \methodname{}, which combines verifiable outcome rewards with selective privileged distillation. We then introduce \benchmarkname{} to evaluate semantic fidelity across interface layouts.

\subsection{\methodname{}}
\label{sec:spaui}
\begin{figure*}[t]
    \centering
    \includegraphics[width=\textwidth]{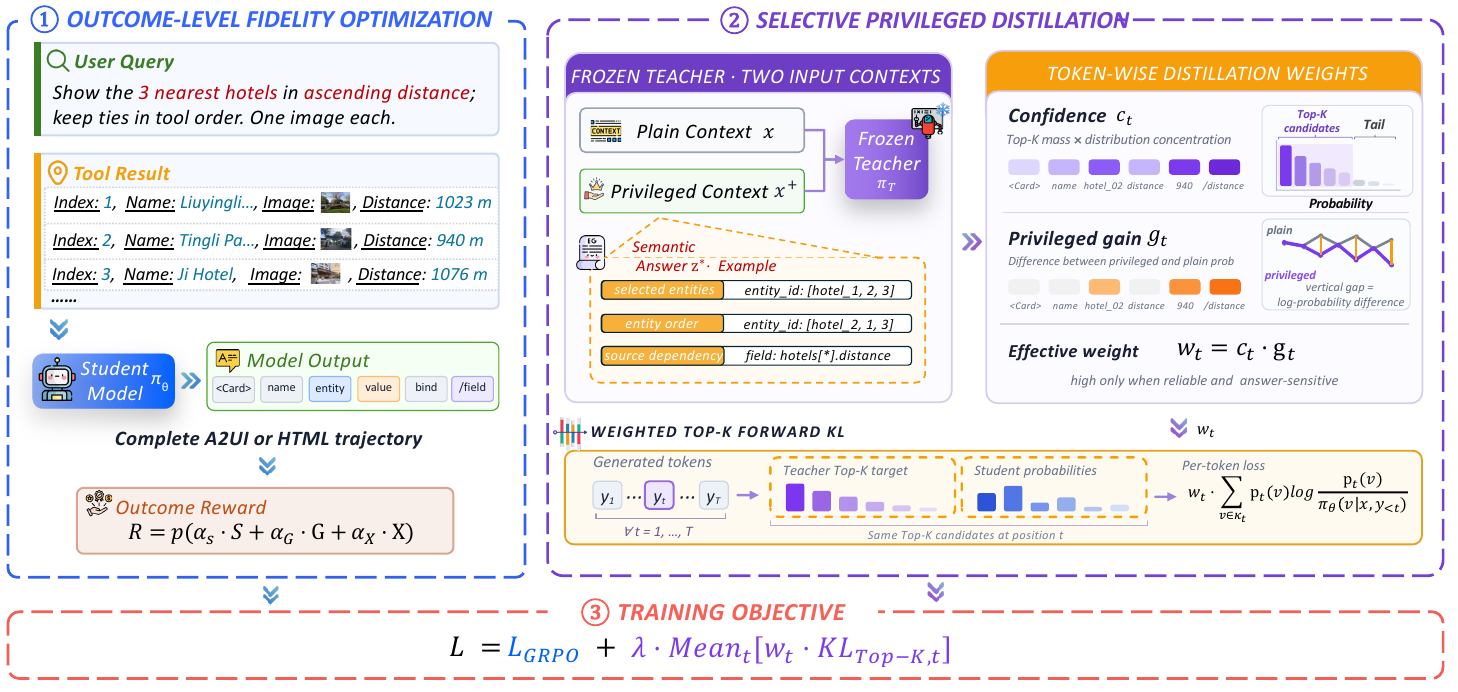}
    \caption{Overall framework of the proposed \methodname{}.}
    \label{fig:method}
\end{figure*}

As shown in Figure~\ref{fig:method}, \methodname{} optimizes Eq.~(\ref{eq:task-objective}) with two complementary signals over the same on-policy student rollouts. Outcome-level fidelity optimization scores each complete interface against $z^\star$, so that any layout conveying the correct content is rewarded. Selective privileged distillation then lets a frozen teacher that observes $z^\star$ supervise individual tokens of these rollouts, focusing on positions where its prediction is reliable and informed by $z^\star$. The two signals are combined as:
\begin{equation}
\mathcal L_{\text{\methodname{}}}=\mathcal L_{\mathrm{GRPO}}+\lambda\,\mathcal L_{\mathrm{distill}},
\label{eq:objective}
\end{equation}
where $\lambda$ balances them. Both $z^\star$ and the teacher are used only during training; at inference, the student generates $y$ from $x$ alone.

\paragraph{Outcome-Level Fidelity Optimization.}
This component optimizes request fulfillment without tying the student to a reference layout. Since $V$ gives no credit to partially correct interfaces, we instantiate it with a graded rule-based reward and optimize it with GRPO:
\begin{equation}
R(y)=p\,\big(\alpha_S S+\alpha_G G+\alpha_X X\big),
\label{eq:reward}
\end{equation}
where $p=\mathbf 1~[y\models C]$ gates format validity and the nonnegative weights $\alpha_S,\alpha_G,\alpha_X$ sum to one. The semantic score $S\in[0,1]$ measures how well $y$ conveys $z^\star$, including entity selection, ordering, facts, and derived values. Grounding $G$ and representation integrity $X$ add format-specific checks, such as whether correct facts are bound to rendered components and whether component references are valid (Appendix~\ref{app:evaluation}). For each input $x$, we sample $n$ interfaces $\{y^i\}_{i=1}^n$ from the student and compute group-relative advantages~\citep{shao2024deepseekmath}:
\begin{equation}
A^i=\frac{R(y^i)-\operatorname{mean}\big(\{R(y^j)\}_{j=1}^n\big)}{\operatorname{std}\big(\{R(y^j)\}_{j=1}^n\big)},
\label{eq:advantage}
\end{equation}
which are assigned to all tokens of $y^i$ in the GRPO objective $\mathcal L_{\mathrm{GRPO}}$. Because $R$ is computed from $C$ and $z^\star$ rather than from a reference interface, different layouts that convey the same answer can receive the same reward.

\paragraph{Selective Privileged Distillation.}
However, outcome-level rewards do not identify which positions in a long output determine semantic correctness. We therefore build on on-policy distillation (OPD), in which a teacher provides token-level distributional supervision along rollouts sampled from the current student policy~\citep{agarwal2024onpolicy}. To make this supervision sensitive to the task's semantic requirements, we follow privileged self-distillation~\citep{zhao2026selfdistilled}. The teacher $\pi_{\mathrm T}$ is a frozen copy of the initial student that additionally observes the semantic answer through the privileged input $x^+=(x,z^\star)$ (Appendix~\ref{app:privileged-context}). For a rollout $y$, let $p_t(v)=\pi_{\mathrm T}(v\mid x^+,y_{<t})$ and let $\mathcal K_t$ contain its $K$ most probable tokens at position $t$. The student is aligned to the teacher with a Top-$K$ forward KL:
\begin{equation}
\mathrm{KL}_t=\sum_{v\in\mathcal K_t}p_t(v)\log\frac{p_t(v)}{\pi_\theta(v\mid x,y_{<t})},
\label{eq:topk-kl}
\end{equation}
where both distributions keep their full-vocabulary normalization. Averaging $\mathrm{KL}_t$ uniformly would treat every teacher prediction as equally useful. We instead weight each position by two factors.

\textit{Teacher confidence} addresses reliability. Even with privileged information, the teacher can be uncertain at some positions: a Top-$K$ target is weak when $\mathcal K_t$ covers little probability mass and ambiguous when the retained probabilities are diffuse. Distilling such targets uniformly can amplify uncertain teacher preferences. With $m_t=\sum_{v\in\mathcal K_t}p_t(v)$ and $\tilde p_t(v)=p_t(v)/m_t$, we define:
\begin{equation}
\begin{aligned}
c_t&=m_t\Big(1-\frac{H_t}{\log K}\Big),\\
H_t&=-\textstyle\sum_{v\in\mathcal K_t}\tilde p_t(v)\log\tilde p_t(v),
\end{aligned}
\label{eq:confidence}
\end{equation}
so that $c_t$ is high only when retained candidates cover most of mass and express a clear preference.

\textit{Privileged gain} identifies positions informed by $z^\star$. A confident teacher is not necessarily informative: it may be equally certain about routine syntax and layout tokens that $z^\star$ does not affect. We therefore measure whether $z^\star$ changes the same teacher's judgment of the student's token, using the same prefix with and without the semantic answer:
\begin{equation}
\begin{aligned}
\ell_t^{+}&=\log\pi_{\mathrm T}(y_t\mid x^+,y_{<t}),\\
\ell_t&=\log\pi_{\mathrm T}(y_t\mid x,y_{<t}).
\end{aligned}
\label{eq:teacher-context-scores}
\end{equation}
We map absolute difference to a bounded weight:
\begin{equation}
g_t=1-\exp\Big(-\frac{|\ell_t^{+}-\ell_t|}{\tau}\Big),
\label{eq:gain}
\end{equation}
where $\tau>0$ controls the sensitivity. The gain $g_t$ is close to zero when $z^\star$ leaves the teacher's judgment unchanged, and increases when $z^\star$ either strengthens or weakens teacher's support for $y_t$.

Combining both factors, the distillation loss is
\begin{equation}
\mathcal L_{\mathrm{distill}}=\operatorname{Mean}_t\big[\,c_t\,g_t\,\mathrm{KL}_t\,\big],
\label{eq:distill}
\end{equation}
where $c_t$ and $g_t$ are stop-gradient weights and only the student is updated. Thus $c_tg_t$ decides where to distill, while the privileged teacher distribution decides the direction of the update.

Through this joint optimization, \methodname{} aligns complete-interface behavior with request-level correctness while concentrating supervision on reliable, answer-sensitive tokens, without prescribing a reference layout.

\subsection{\benchmarkname{}}
\label{sec:benchmark}
Existing UI benchmarks compare outputs with reference designs or test their functionality, and therefore cannot tell whether an interface conveys the correct result of the requested operations. We construct \benchmarkname{}, which pairs each request over a real tool result with a layout-independent semantic answer $z^\star$, as follows.

\paragraph{Context Collection.}
We collect 60 real tool calls from 30 tool families, covering local services, public data, scientific information, and other domains, with results ranging from flat lists and nested trees to graphs, matrices, and multidimensional statistics. We keep only results with enough distinct entities and value variation to support the target operations, and freeze them as the contexts $T$.

\paragraph{Task Instantiation.}
For each context, we instantiate eight request types covering display, sorting, cross-region copying, relational reasoning, and aggregation (Appendix~\ref{app:operations}), yielding 480 tasks, 88 of which require images. A deterministic executor computes $z^\star=\mathcal E(q,T)$ for each task, including the required entities, order, facts, derived values, ownership relations, and image attribution, and validates it against the frozen context.

\paragraph{Output Representations.}
Each task is posed under two output contracts: HTML, a free-form markup language, and A2UI~\citep{a2ui2026spec}, a declarative protocol that composes an interface from catalog components bound to a data model. Both share the same $z^\star$. We additionally ask models to output $z^\star$ directly as structured JSON, a non-UI control that measures semantic execution without interface construction. Appendices~\ref{app:evaluation}, \ref{app:manual-audit}, and \ref{app:worked-oracles} describe the evaluator, a manual reliability audit, and worked examples.

\paragraph{\rev{External Generalization Suite (\benchmarkname{}-Ext).}}
\rev{To further assess generalization beyond synthetic templates and our benchmark executor, we additionally construct a 70-task human-authored external evaluation suite spanning 13 unseen public APIs (40 tasks; e.g., NPM, Hugging Face, Crates, Docker Hub, OpenFDA, Nobel Prize, TVMaze) and 10 unseen tool families (30 tasks). Ground-truth entities, ordering, required facts, and derived values are manually curated from raw API JSON without invoking our synthetic executor and frozen prior to inference (Section~\ref{sec:external-bench}).}

\begin{table*}[t]
\centering
\small
\setlength{\tabcolsep}{3.2pt}
\renewcommand{\arraystretch}{1.05}
\caption{Main results (\%). Strict, Sem, and Fmt are percentages of the 480 tasks; $S$ is the mean semantic score scaled to 0--100. Bold and underline indicate the best and runner-up results among open-weight models (the above two categories), including \methodname{}. Italics mark hosted API results exceeding \methodname{} on the corresponding metric.}
\label{tab:main}
\resizebox{\textwidth}{!}{%
\begin{tabular}{c|l|cccccccccccc}
\toprule
\multirow{2}{*}{Category}
& \multicolumn{1}{c|}{\multirow{2}{*}{Model / Method}}
& \multicolumn{4}{c}{A2UI}
& \multicolumn{4}{c}{JSON}
& \multicolumn{4}{c}{HTML} \\
\cmidrule(lr){3-6}
\cmidrule(lr){7-10}
\cmidrule(lr){11-14}

& & Strict $\uparrow$ & Sem $\uparrow$ & $S\uparrow$ & Fmt $\uparrow$
& Strict $\uparrow$ & Sem $\uparrow$ & $S\uparrow$ & Fmt $\uparrow$
& Strict $\uparrow$ & Sem $\uparrow$ & $S\uparrow$ & Fmt $\uparrow$ \\
\midrule

\multirow{2}{*}{\shortstack[c]{UI-\\specialized}}
& WebGenAgent-LM-7B-Step-GRPO\textsuperscript{\(\dagger\)}
& 1.67 & 1.67 & 24.20 & 75.00
& 7.08 & 7.29 & 19.71 & 65.21
& 3.13 & 3.33 & 22.68 & 94.38 \\

& Macaron-A2UI-Tall\textsuperscript{\(\dagger\)}
& 6.25 & 8.54 & 37.99 & 70.83
& 11.67 & 13.54 & 49.48 & \textbf{100.00}
& 9.58 & 9.79 & 52.43 & 93.13 \\

\midrule

\multirow{4}{*}{\shortstack[c]{General-\\purpose}}
& Seed-OSS-36B-Instruct\textsuperscript{\(\dagger\)}
& 12.08 & \underline{16.46} & \underline{64.95} & 58.13
& 22.92 & 23.33 & \underline{57.65} & \textbf{100.00}
& \underline{21.25} & \underline{21.46} & \underline{67.69} & 95.00 \\

& Qwen3-14B
& 12.29 & 13.75 & 55.68 & \underline{98.13}
& 16.46 & 16.67 & 48.93 & \textbf{100.00}
& 15.21 & 15.21 & 56.44 & \underline{96.88} \\

& Qwen3-32B\textsuperscript{\(\dagger\)}
& \underline{13.33} & 15.83 & 55.30 & 89.38
& \underline{24.38} & \underline{24.58} & 56.17 & \textbf{100.00}
& 20.63 & 20.83 & 60.02 & 96.67 \\

& \rev{GLM-4-9B-0414\textsuperscript{\(\dagger\)}}
& \rev{1.88} & \rev{2.50} & \rev{19.50} & \rev{36.25}
& \rev{11.46} & \rev{11.67} & \rev{36.95} & \rev{98.75}
& \rev{7.71} & \rev{7.71} & \rev{42.34} & \rev{93.54} \\
\midrule
\multirow{2}{*}{\shortstack[c]{\rev{Proposed}\\\rev{Method}}}
& \textbf{\methodname{} (Qwen3-14B)}
& \textbf{39.79} & \textbf{40.21} & \textbf{77.17} & \textbf{98.96}
& \textbf{36.25} & \textbf{36.46} & \textbf{67.65} & \underline{99.58}
& \textbf{40.83} & \textbf{41.67} & \textbf{79.13} & \textbf{98.13} \\

& \rev{\textbf{\methodname{} (GLM-4-9B)}\textsuperscript{\(\dagger\ddagger\)}}
& \rev{27.50} & \rev{27.71} & \rev{61.55} & \rev{94.58}
& \rev{27.71} & \rev{28.54} & \rev{55.83} & \rev{97.92}
& \rev{28.54} & \rev{29.17} & \rev{66.55} & \rev{97.50} \\

\specialrule{0.5pt}{1.5pt}{1pt}
\specialrule{0.5pt}{1pt}{1.5pt}

\multirow{5}{*}{\shortstack[c]{Hosted\\API}}
& DeepSeek-V4-Pro\textsuperscript{\(\dagger\)}
& 21.88 & 21.88 & 62.05 & \textit{99.79}
& 26.88 & 27.08 & 58.28 & \textit{100.00}
& 24.58 & 25.21 & 66.55 & 97.08 \\

& Qwen3.8-Max
& 22.71 & 22.71 & 63.77 & 93.96
& 26.04 & 31.67 & 65.98 & 99.58
& \textit{41.25} & \textit{42.50} & 77.72 & 97.92 \\

& GLM-5.2\textsuperscript{\(\dagger\)}
& 25.00 & 26.04 & 64.61 & 98.75
& 31.25 & 32.50 & 63.83 & \textit{99.79}
& 35.63 & 37.08 & 76.52 & 96.67 \\

& Claude Opus 5\textsuperscript{\(\dagger\)}
& 32.71 & 32.92 & 70.04 & 93.33
& 15.00 & \textit{58.75} & \textit{78.51} & \textit{100.00}
& \textit{52.08} & \textit{52.71} & \textit{80.08} & 91.67 \\

& GPT-5.6 Sol
& \textit{44.38} & \textit{46.67} & 66.73 & 93.13
& \textit{55.83} & \textit{60.42} & \textit{74.43} & \textit{100.00}
& \textit{62.29} & \textit{62.29} & \textit{81.72} & \textit{99.79} \\

\bottomrule
\end{tabular}}

\vspace{3pt}
\begin{minipage}{\textwidth}
\footnotesize
\raggedright
\textsuperscript{\(\dagger\)}\,Format post-processing or native-protocol adaptation is applied where needed; see Appendix~\ref{app:format-processing} for specific procedures. \rev{\textsuperscript{\(\ddagger\)}\,Controlled GLM-4-9B runs share a 50-pair format warmup, identical training data, and a 120-step budget.}
\end{minipage}
\end{table*}

\section{Experimental Setup}
\label{sec:setup}
In this section, we describe the datasets, evaluation metrics, baselines, and implementation details of our experiments.

\paragraph{Datasets.}
We evaluate all models on \benchmarkname{}. For training, we construct 600 additional logical tasks from 100 real tool calls in 20 of its 30 tool families and split them by tool call into 480 training and 120 development tasks. Instantiating each task in both A2UI and HTML yields 960 training and 240 development instances; JSON is used only for evaluation. The training and development calls do not overlap with the benchmark contexts. The remaining ten families are unseen during training and account for 160 of the 480 test tasks.

\paragraph{Evaluation Metrics.}
We use Strict as the primary measure of complete task correctness. We also report format validity (Fmt), exact semantic correctness (Sem), and mean semantic score $S$, separating valid representation, exact request fulfillment, and partial semantic fidelity. Appendix~\ref{app:evaluation} defines these metrics in detail. To assess evaluator reliability, we audit 108 outputs and find unanimous agreement among three annotators and the evaluator on 94.4\% of outputs for both Sem and Strict (Appendix~\ref{app:manual-audit}).

\paragraph{Baselines.}
We compare \methodname{} with general-purpose open-weight LLMs, UI-specialized models, and frontier models accessed through APIs. The open-weight baselines are the base Qwen3-14B, the larger Qwen3-32B~\citep{yang2025qwen3}, and Seed-OSS-36B-Instruct~\citep{bytedance2025seedoss}. The UI-specialized baselines are Macaron-A2UI-Tall~\citep{kong2026macaron}, trained by SFT followed by GRPO with executable-interaction rewards, and WebGenAgent-LM-7B-Step-GRPO~\citep{lu2025webgenagent}, trained by SFT followed by Step-GRPO with screenshot and GUI-agent feedback. The API models are Qwen3.8-Max~\citep{alibaba2026qwen38max}, DeepSeek-V4-Pro~\citep{deepseek2026v4pro}, GLM-5.2~\citep{zai2026glm52}, Claude Opus 5~\citep{anthropic2026claudeopus5}, and GPT-5.6 Sol~\citep{openai2026gpt56sol}. All systems generate A2UI and HTML interfaces and are also evaluated with the structured-JSON semantic control.

\paragraph{Implementation Details.}
All controlled training runs start from Qwen3-14B~\citep{yang2025qwen3} with LoRA~\citep{hu2022lora}. \methodname{} uses learning rate $10^{-4}$, $K=8$, $\tau=1$, and $\lambda=0.5$ for 120 optimizer updates, with $n=4$ rollouts per input; among the tested values, $\lambda=0.5$ also gives the highest development-set Strict accuracy. All reward-based runs use $(\alpha_S,\alpha_G,\alpha_X)=(0.7,0.2,0.1)$. Evaluation uses temperature 0 with thinking disabled. Appendix~\ref{app:training-details} provides data construction, training configurations, SFT target construction, and additional seed results; Appendix~\ref{app:format-processing} details model-specific format post-processing and native-protocol adaptation.

\begin{table*}[t]
\centering
\small
\caption{SFT comparisons and training-objective ablations \rev{on Qwen3-14B (top) and GLM-4-9B-0414 (bottom); best values within each backbone are bold.}}
\label{tab:ablation}
\begin{tabular*}{\textwidth}{@{\extracolsep{\fill}}lcccccrrr@{}}
\toprule
Method & SFT & GRPO & OPD & Conf. & Gain & A2UI & JSON & HTML \\
\midrule
Base & \no & \no & \no & \no & \no & 12.29\% & 16.46\% & 15.21\% \\
Template SFT & \yes & \no & \no & \no & \no & 35.00\% & 27.92\% & \textbf{42.71\%} \\
Hybrid SFT & \yes & \no & \no & \no & \no & 30.21\% & 28.96\% & 33.33\% \\
\midrule
GRPO-only & \no & \yes & \no & \no & \no & 26.88\% & 24.38\% & 24.79\% \\
Top-$K$ OPD-only & \no & \no & \yes & \no & \no & 30.21\% & 32.50\% & 29.38\% \\
GRPO + Top-$K$ OPD & \no & \yes & \yes & \no & \no & 33.33\% & 33.96\% & 33.13\% \\
GRPO + Confidence-OPD & \no & \yes & \yes & \yes & \no & 33.96\% & 32.50\% & 34.58\% \\
GRPO + Gain-OPD & \no & \yes & \yes & \no & \yes & 36.04\% & 36.04\% & 35.63\% \\
\textbf{\methodname{}} & \no & \yes & \yes & \yes & \yes & \textbf{39.79\%} & \textbf{36.25\%} & 40.83\% \\
\midrule
\rev{Base (GLM-4-9B)} & \rev{\no} & \rev{\no} & \rev{\no} & \rev{\no} & \rev{\no} & \rev{1.88\%} & \rev{11.46\%} & \rev{7.71\%} \\
\rev{Template SFT (GLM-4-9B)} & \rev{\yes} & \rev{\no} & \rev{\no} & \rev{\no} & \rev{\no} & \rev{22.50\%} & \rev{21.46\%} & \rev{\textbf{29.38\%}} \\
\rev{GRPO + Top-$K$ OPD (GLM-4-9B)} & \rev{\no} & \rev{\yes} & \rev{\yes} & \rev{\no} & \rev{\no} & \rev{22.08\%} & \rev{24.38\%} & \rev{28.96\%} \\
\rev{\textbf{\methodname{} (GLM-4-9B)}} & \rev{\no} & \rev{\yes} & \rev{\yes} & \rev{\yes} & \rev{\yes} & \rev{\textbf{27.50\%}} & \rev{\textbf{27.71\%}} & \rev{28.54\%} \\
\bottomrule
\end{tabular*}
\end{table*}

\section{Experimental Results}
\label{sec:experiments}
In this section, we first present the overall performance of \methodname{}. We then analyze the contributions of its training objectives and the relationship between task correctness and layout diversity. Finally, we examine sensitivity to the distillation coefficient, generalization to unseen tool families, and the token-level behavior of selective supervision.

\subsection{Main Results}
\label{sec:results}
The overall performance of \methodname{} and the evaluated baselines on \benchmarkname{} is shown in Table~\ref{tab:main}. The base Qwen3-14B achieves high format validity (98.13\% on A2UI and 96.88\% on HTML) but low Strict accuracy (12.29\% and 15.21\%, respectively), revealing a clear gap between valid interface generation and faithful request fulfillment. \methodname{} improves Strict accuracy by 27.50, 19.79, and 25.62 percentage points on A2UI, the structured-JSON control, and HTML, respectively. Mean semantic scores also increase from 55.68 to 77.17 on A2UI and from 56.44 to 79.13 on HTML, indicating broader improvements in semantic fidelity. Detailed results by operation type are provided in Appendix~\ref{app:operation-results}.

\methodname{} achieves the highest Strict accuracy among evaluated open-weight and UI-specialized models across three representations, outperforming larger Qwen3-32B and Seed-OSS-36B models. Notably, UI-specialized baselines exhibit high format validity but limited semantic correctness: WebGenAgent achieves 94.38\% HTML validity but only 3.13\% Strict accuracy, while Macaron-A2UI-Tall reaches 6.25\% A2UI Strict accuracy. These results suggest that UI-oriented training objectives do not necessarily ensure faithful execution of semantic operations. Compared with hosted API models, \methodname{} ranks second in A2UI and JSON Strict accuracy, surpassed only by GPT-5.6 Sol, while three API models achieve higher HTML Strict accuracy. Moreover, \methodname{} achieves the highest A2UI mean semantic score (77.17) across evaluated models. Overall, these findings demonstrate that targeted semantic supervision enables a 14B model to outperform larger open-weight and UI-specialized alternatives while remaining competitive with several hosted API models.

\rev{These gains also transfer to a smaller non-Qwen backbone. On GLM-4-9B-0414, \methodname{} raises Strict accuracy from 1.88\% to 27.50\% on A2UI, from 11.46\% to 27.71\% on JSON, and from 7.71\% to 28.54\% on HTML, while improving mean semantic scores across all three formats (Table~\ref{tab:main}). Under controlled comparisons (Table~\ref{tab:ablation}), \methodname{} outperforms both uniform GRPO + Top-$K$ OPD and Template SFT in overall Strict accuracy (27.92\% vs.\ 25.14\% and 24.44\%) while preserving substantially more distinct HTML skeletons than Template SFT (209 vs.\ 47). Warmup and extraction details for the GLM-4-9B controls are provided in Appendix~\ref{app:training-details}.}

\subsection{Ablation Study}
\label{sec:ablations}
Table~\ref{tab:ablation} first examines whether outcome optimization and privileged distillation provide complementary supervision. Combining GRPO with uniform Top-$K$ OPD improves Strict accuracy over GRPO alone from 26.88\% to 33.33\% on A2UI and from 24.79\% to 33.13\% on HTML. It also outperforms Top-$K$ OPD alone, which reaches 30.21\% and 29.38\%, respectively. The combination therefore benefits from both sequence-level task feedback and token-level teacher supervision.

We then evaluate whether the confidence $c_t$ and privileged gain $g_t$ further improve this combined objective. Relative to uniform OPD, gain weighting raises Strict accuracy from 33.33\% to 36.04\% on A2UI, from 33.96\% to 36.04\% on JSON, and from 33.13\% to 35.63\% on HTML, while confidence weighting alone yields smaller and less consistent changes. Using their product produces the strongest results, further increasing accuracy to 39.79\%, 36.25\%, and 40.83\%, respectively. This progression shows that gain-based token selection provides the main improvement over uniform OPD, while confidence weighting strengthens it by discounting less reliable teacher distributions.

\subsection{Layout Diversity}
\label{sec:diversity}
We then examine whether improvements in task correctness preserve variation in the generated interfaces. We compare \methodname{} with two SFT baselines trained on the same tasks. Template SFT learns from correct targets instantiated with three predefined layouts per format, while Hybrid SFT uses evaluator-passing teacher generations when available and template targets otherwise. Details are provided in Appendix~\ref{app:training-details}.

\begin{figure}[t]
\centering
\includegraphics[width=\columnwidth]{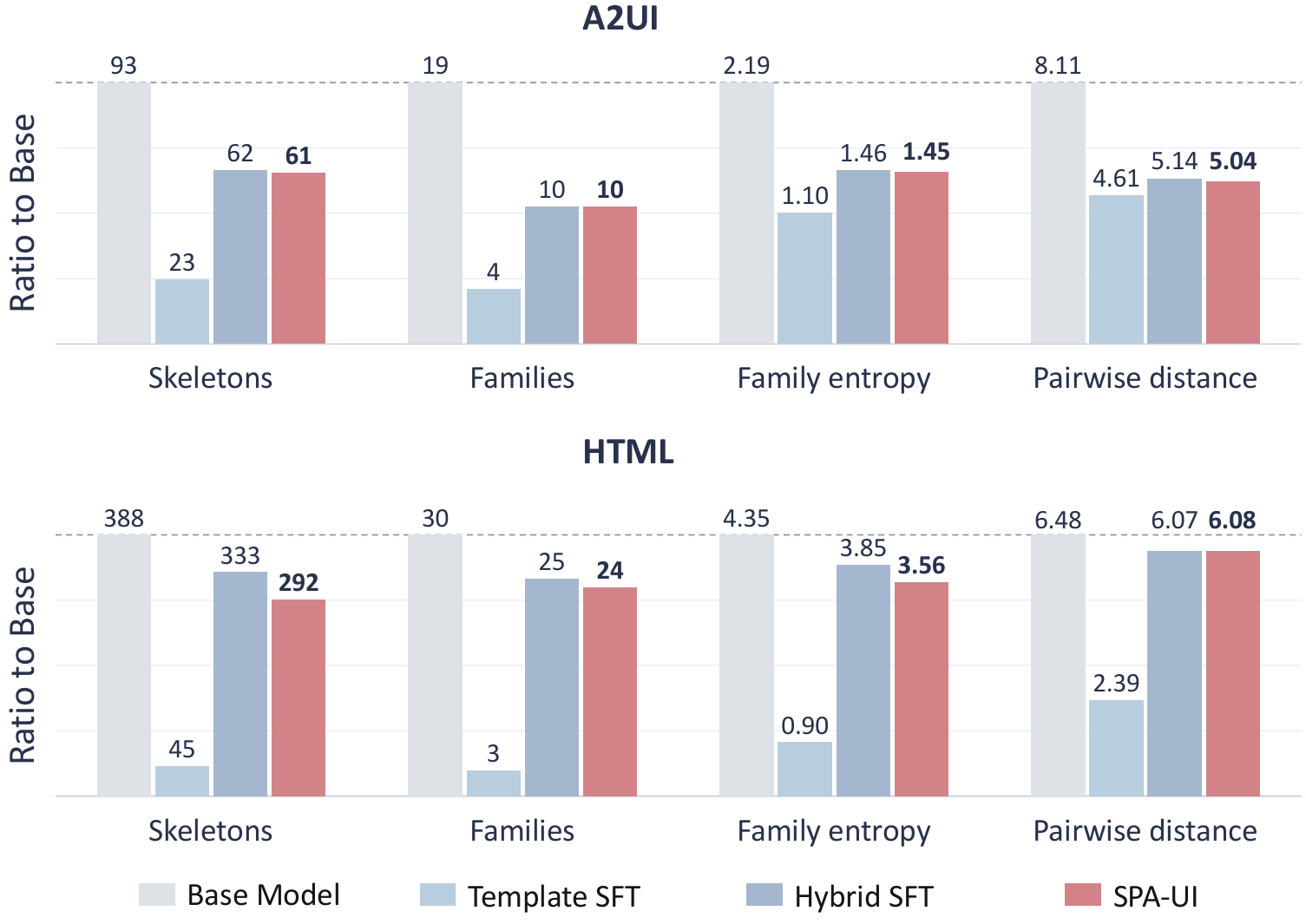}
\caption{Structural diversity of A2UI and HTML outputs. Bars are normalized by the base model.}
\label{fig:diversity}
\end{figure}

\begin{figure}[t]
\centering
\includegraphics[width=\columnwidth]{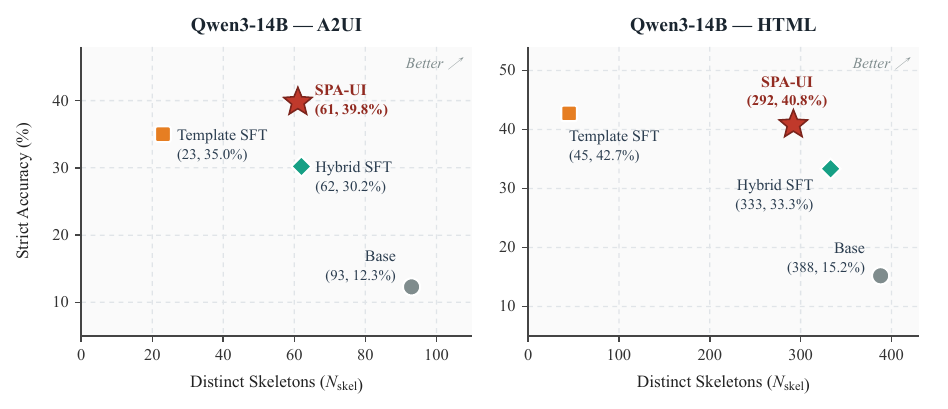}
\caption{\rev{Strict accuracy vs.\ structural diversity ($N_{\mathrm{skel}}$) on Qwen3-14B across A2UI (left) and HTML (right).}}
\label{fig:tradeoff-2d}
\end{figure}

Figure~\ref{fig:diversity} measures layout diversity using the number of distinct skeletons and structural families, family entropy, and mean pairwise distance; Appendix~\ref{app:layout-diversity} provides the metric definitions. \rev{Figure~\ref{fig:tradeoff-2d} further plots the 2D accuracy--diversity trade-off directly.} Template SFT achieves 35.00\% Strict accuracy on A2UI and 42.71\% on HTML, but generates only 23 and 45 distinct skeletons, respectively, compared with 61 and 292 for \methodname{} \rev{(and trails \methodname{} in 3-format overall Strict: 35.21\% vs.\ 38.96\%)}. Hybrid SFT preserves substantially more structural variation than Template SFT, but remains less accurate than \methodname{} on both A2UI (30.21\% vs.\ 39.79\%) and HTML (33.33\% vs.\ 40.83\%) under comparable diversity. Compared with Base model, \methodname{} produces fewer distinct structures but retains 292 HTML skeletons and a similar mean pairwise distance (6.08 vs.\ 6.48). Overall, \methodname{} improves task correctness without collapsing to a small set of interface structures, while the stronger HTML result of Template SFT is accompanied by a substantial reduction in layout diversity. \rev{Moreover, headless Chromium ($1280\times 800$) checks confirm that \methodname{} preserves clean, readable HTML rendering across 95.7\%--100.0\% of outputs (Appendix~\ref{app:manual-audit}).}

\begin{table}[t]
\centering
\footnotesize
\caption{Selective vs. Uniform Distillation across Distillation Strengths.}
\label{tab:lambda}
\begin{tabular*}{\columnwidth}{@{\extracolsep{\fill}}lrrrr@{}}
\toprule
OPD variant & $\lambda$ & A2UI & JSON & HTML \\
\midrule
GRPO + Top-$K$ OPD & 0.25 & 35.00 & 31.67 & 35.63 \\
GRPO + Top-$K$ OPD & 0.5 & 33.33 & 33.96 & 33.13 \\
GRPO + Top-$K$ OPD & 1.0 & 29.79 & 33.13 & 32.08 \\
\midrule
\methodname{} & 0.25 & 37.92 & 34.58 & 37.50 \\
\methodname{} & 0.5 & \textbf{39.79} & \textbf{36.25} & \textbf{40.83} \\
\methodname{} & 1.0 & 33.54 & 33.33 & 35.21 \\
\bottomrule
\end{tabular*}
\end{table}

\subsection{Sensitivity to the Distillation Coefficient}
To distinguish selective token weighting from the effect of overall distillation strength, we compare \methodname{} with uniform GRPO + Top-$K$ OPD at $\lambda\in\{0.25,0.5,1.0\}$. Other training configurations are held fixed. This comparison tests whether adjusting a single global coefficient can recover the gains from selective supervision.

Changing $\lambda$ does not close the gap between uniform OPD and selective weighting. At every matched coefficient, \methodname{} outperforms uniform GRPO + Top-$K$ OPD in A2UI, JSON, and HTML (Table~\ref{tab:lambda}); its main configuration at $\lambda=0.5$ also exceeds the best uniform result for each format anywhere in the tested grid. Thus, tuning a single global coefficient does not reproduce the benefit of confidence--gain weighting within this range.

\begin{table*}[!t]
\centering
\small
\caption{\rev{Zero-shot evaluation on \benchmarkname{}-Ext (70 human-authored non-templated tasks across 13 unseen public APIs and 10 unseen tool families). Strict is in \%, and $S$ is the mean semantic score scaled to 0--100.}}
\label{tab:external-bench}
\begin{tabular*}{\textwidth}{@{\extracolsep{\fill}}lrrrrrrrr@{}}
\toprule
\multirow{2}{*}{\rev{Backbone \& Method}} & \multicolumn{2}{c}{\rev{A2UI}} & \multicolumn{2}{c}{\rev{HTML}} & \multicolumn{2}{c}{\rev{JSON}} & \multicolumn{2}{c}{\rev{Overall (All 70)}} \\
\cmidrule(lr){2-3} \cmidrule(lr){4-5} \cmidrule(lr){6-7} \cmidrule(lr){8-9}
 & \rev{Strict $\uparrow$} & \rev{$S\uparrow$} & \rev{Strict $\uparrow$} & \rev{$S\uparrow$} & \rev{Strict $\uparrow$} & \rev{$S\uparrow$} & \rev{Strict $\uparrow$} & \rev{$S\uparrow$} \\
\midrule
\rev{Qwen3-14B Base} & \rev{10.0} & \rev{60.9} & \rev{20.0} & \rev{74.5} & \rev{22.9} & \rev{63.3} & \rev{17.6} & \rev{66.2} \\
\rev{\textbf{Qwen3-14B \methodname{}}} & \rev{\textbf{21.4}} & \rev{\textbf{69.4}} & \rev{\textbf{28.6}} & \rev{\textbf{80.4}} & \rev{\textbf{31.4}} & \rev{\textbf{65.8}} & \rev{\textbf{27.1}} & \rev{\textbf{71.9}} \\
\midrule
\rev{GLM-4-9B Base} & \rev{5.7} & \rev{17.2} & \rev{10.0} & \rev{61.3} & \rev{15.7} & \rev{53.2} & \rev{10.5} & \rev{43.9} \\
\rev{\textbf{GLM-4-9B \methodname{}}} & \rev{\textbf{11.4}} & \rev{\textbf{58.5}} & \rev{\textbf{20.0}} & \rev{\textbf{69.9}} & \rev{\textbf{27.1}} & \rev{\textbf{63.0}} & \rev{\textbf{19.5}} & \rev{\textbf{63.8}} \\
\bottomrule
\end{tabular*}
\end{table*}

\subsection{\rev{Generalization}}
\label{sec:seen-unseen}
\label{sec:external-bench}
\begin{figure}[t]
    \centering
    \includegraphics[width=\columnwidth]{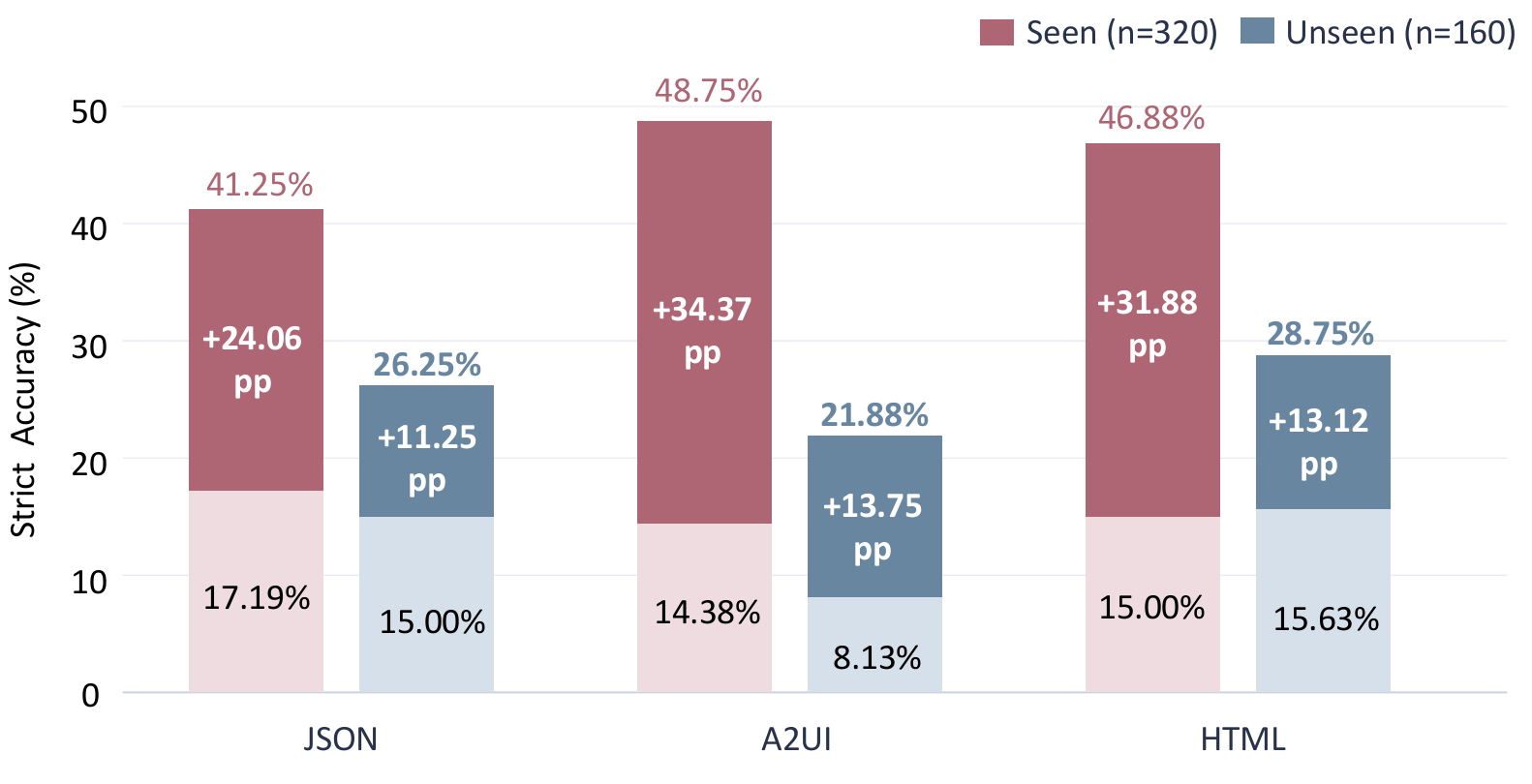}
    \caption{Strict accuracy on seen and unseen tool families. Numbers inside the bars are the gains of \methodname{}.}
    \label{fig:seen-unseen}
\end{figure}

Since training covers 20 of the 30 tool families, the gains might come from memorizing recurring tool schemas. We therefore split the test set into 320 tasks from seen families and 160 tasks from the ten unseen families, whose schemas and result structures never appear in training. As shown in Figure~\ref{fig:seen-unseen}, \methodname{} improves Strict accuracy on unseen families in all three formats, from 8.13\% to 21.88\% on A2UI, from 15.63\% to 28.75\% on HTML, and from 15.00\% to 26.25\% on JSON. 

\rev{We further evaluate zero-shot generalization on \benchmarkname{}-Ext, whose 70 non-templated requests span 13 unseen public APIs and 10 unseen tool families with manually curated answers. As shown in Table~\ref{tab:external-bench}, \methodname{} improves Strict accuracy across all three formats on both Qwen3-14B (17.6\% to 27.1\% overall) and GLM-4-9B (10.5\% to 19.5\%), including consistent gains on the 40 unseen public API tasks (reaching 27.5\% on both backbones) and on multi-step compositional requests (7.2\% to 13.0\% on Qwen3-14B and 3.6\% to 11.6\% on GLM-4-9B). Together with the unseen-family split, these results indicate that the learned semantic fidelity transfers beyond our training schemas, request templates, and benchmark executor. Nevertheless, the larger gains on seen families indicate a substantial remaining generalization gap.}

\subsection{Where Does Selective Supervision Act?}
\label{sec:gain-analysis}
\begin{figure}[t]
    \centering
    \includegraphics[width=\columnwidth]{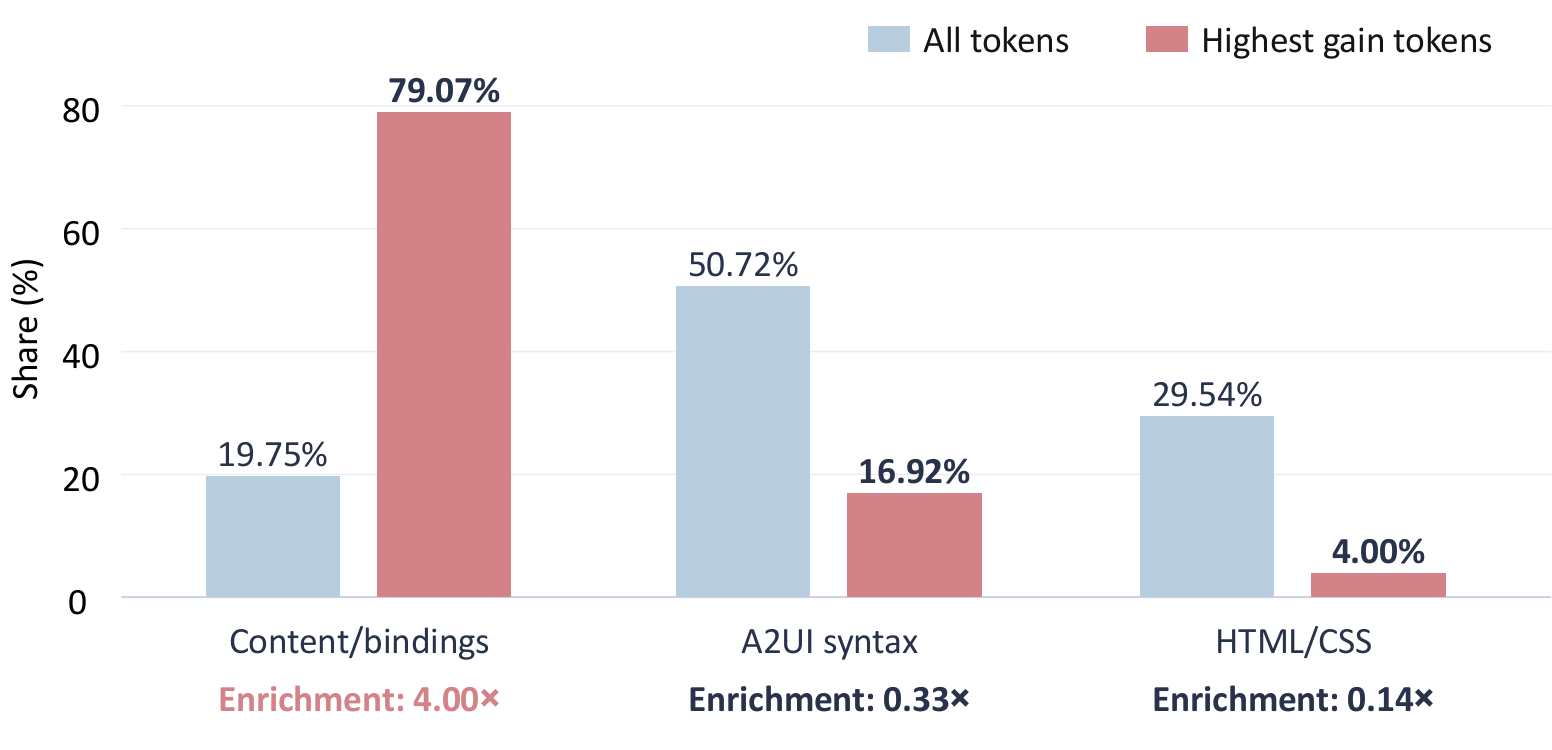}
    \caption{Token-region composition of the pooled highest-$g_t$ sample and all rollout tokens.}
    \label{fig:gain-summary}
\end{figure}

\methodname{} assumes that the privileged answer affects the teacher mainly at content decisions. To examine this, we take the 20 tokens with the highest $g_t$ at each of the 120 training steps, classify the pooled tokens by output region, and compare their composition with all 3.32M rollout tokens (Figure~\ref{fig:gain-summary}). Enrichment is the share of a region in the pooled sample divided by its share among all tokens.

The privileged gain is small for most tokens: its mean is 0.019, and only 3.81\% of tokens have $g_t\ge0.1$. The high-gain tokens are concentrated in content regions. Semantic content and binding positions make up 19.75\% of all tokens but 79.07\% of the pooled sample, a 4.00$\times$ enrichment, whereas A2UI component syntax and HTML tags and CSS are depleted to 0.33$\times$ and 0.14$\times$. A2UI data-binding paths are the most enriched region (18.57$\times$), showing that $z^\star$ informs not only which values to display but also which component each value is attached to.

\rev{Across 240 stratified training rollouts, $g_t$ also behaves consistently with correctness (Table~\ref{tab:gain-correct-wrong} in Appendix~\ref{app:gain-analysis}): correct source facts receive minimal weight ($g_t=0.030$), whereas erroneous source facts receive $>6\times$ higher gain with decreased teacher support (88.5\%); on derived calculations, both correct and incorrect spans remain answer-sensitive ($g_t\approx 0.48$--$0.51$), but privileged context shifts teacher support in opposite directions (increasing on 94.1\% of correct spans vs.\ decreasing on 76.8\% of incorrect spans).}

\section{Conclusion}
In this paper, we propose \methodname{}, a framework that improves faithfulness in UI generation through verifiable outcome rewards and selective privileged distillation. Experiments on \benchmarkname{} show that \methodname{} raises the Strict accuracy of Qwen3-14B from 12.29\% to 39.79\% on A2UI and from 15.21\% to 40.83\% on HTML, improves performance on both seen and unseen tool families, and does not collapse generation to a small set of interface structures. Further analysis supports the contribution of selective weighting and shows that high-gain positions are concentrated in semantic content and bindings, highlighting the value of fine-grained semantic supervision for faithful UI generation without fixed layouts. Building on these findings, an important direction is to extend semantic verification to multi-turn interface generation and complement it with visual and user-centered evaluation in the future.

\section*{Limitations}
\label{sec:limitations}
\methodname{} improves task correctness while retaining varied interface structures. However, multi-statistic aggregation remains the primary bottleneck (6.7\% Strict in A2UI and HTML; Appendix~\ref{app:operation-results}), \rev{and under non-thinking single-pass decoding, multi-step filtering and floating-point arithmetic still leave a gap to frontier hosted models.} In addition, \benchmarkname{} targets single-turn deterministic requests over fixed contexts, and does not cover tool selection, multi-turn editing, or ambiguity resolution. \rev{Finally, semantic fidelity, structural diversity, and objective render health (Appendix~\ref{app:manual-audit}) do not establish subjective aesthetic preference or end-to-end human usability.}

\section*{Ethical Considerations}
\label{sec:ethics}
We evaluate frozen tool returns under output contracts that exclude scripts and ungrounded resources. The released contexts consist of public API responses and may retain public names or usernames when they are part of the source records; we do not intentionally collect private user data or authentication credentials. Generated interfaces may nevertheless misstate prices, locations, health information, or statistics. Remaining failures require source tracing, risk-aware deployment, and human review; the method is not sufficiently reliable for high-stakes decisions.

\bibliography{custom}

@inproceedings{lu2025toolsandbox,
  title = {{ToolSandbox}: A Stateful, Conversational, Interactive Evaluation Benchmark for {LLM} Tool Use Capabilities},
  author = {Lu, Jiarui and Holleis, Thomas and Zhang, Yizhe and Aumayer, Bernhard and Nan, Feng and Bai, Haoping and Ma, Shuang and Ma, Shen and Li, Mengyu and Yin, Guoli and Wang, Zirui and Pang, Ruoming},
  booktitle = {Findings of the Association for Computational Linguistics: NAACL},
  pages = {1160--1183},
  year = {2025},
  doi = {10.18653/v1/2025.findings-naacl.65},
  url = {https://aclanthology.org/2025.findings-naacl.65/}
}

@inproceedings{alazraki2025meta,
  title = {Meta-Reasoning Improves Tool Use in Large Language Models},
  author = {Alazraki, Lisa and Rei, Marek},
  booktitle = {Findings of the Association for Computational Linguistics: NAACL},
  pages = {7900--7912},
  year = {2025},
  doi = {10.18653/v1/2025.findings-naacl.440},
  url = {https://aclanthology.org/2025.findings-naacl.440/}
}

@inproceedings{luo2025selftraining,
  title = {Self-Training Large Language Models for Tool-Use Without Demonstrations},
  author = {Luo, Ne and Gema, Aryo Pradipta and He, Xuanli and Van Krieken, Emile and Lesci, Pietro and Minervini, Pasquale},
  booktitle = {Findings of the Association for Computational Linguistics: NAACL},
  pages = {1253--1271},
  year = {2025},
  doi = {10.18653/v1/2025.findings-naacl.69},
  url = {https://aclanthology.org/2025.findings-naacl.69/}
}

@inproceedings{si2024design2code,
  title = {Design2Code: Benchmarking Multimodal Code Generation for Automated Front-End Engineering},
  author = {Si, Chenglei and Zhang, Yanzhe and Li, Ryan and Yang, Zhengyuan and Liu, Ruibo and Yang, Diyi},
  booktitle = {Proc. of the Conference of the Nations of the Americas Chapter of the Association for Computational Linguistics: Human Language Technologies (NAACL-HLT)},
  pages = {3956--3974},
  year = {2025},
  doi = {10.18653/v1/2025.naacl-long.199},
  url = {https://aclanthology.org/2025.naacl-long.199/}
}

@article{kong2026macaron,
  title = {Macaron-{A2UI}: A Model for Generative {UI} in Personal Agents},
  author = {Kong, Fancy and Zheng, Congjie and Zhuang, Murphy and Yang, Rio and Zhang, Sueky and Fu, Hao and Jin, Gene and Cao, Song and Chen, Kaijie and Chen, Andrew and Ma, Pony},
  journal = {arXiv preprint arXiv:2605.24830},
  year = {2026},
  url = {https://arxiv.org/abs/2605.24830}
}

@misc{a2ui2026spec,
  author = {{A2UI Project}},
  title = {{A2UI}: Agent-to-User Interface},
  year = {2026},
  howpublished = {GitHub repository and protocol specification},
  url = {https://github.com/a2ui-project/a2ui},
  note = {Accessed 2026-09-03}
}

@inproceedings{agarwal2024onpolicy,
  title = {On-Policy Distillation of Language Models: Learning from Self-Generated Mistakes},
  author = {Agarwal, Rishabh and Vieillard, Nino and Zhou, Yongchao and Stanczyk, Piotr and Garea, Sabela Ramos and Geist, Matthieu and Bachem, Olivier},
  booktitle = {Proc. of the International Conference on Learning Representations (ICLR)},
  year = {2024},
  url = {https://proceedings.iclr.cc/paper_files/paper/2024/hash/5be69a584901a26c521c2b51e40a4c20-Abstract-Conference.html}
}

@article{vapnik2009privileged,
  title = {A New Learning Paradigm: Learning Using Privileged Information},
  author = {Vapnik, Vladimir and Vashist, Akshay},
  journal = {Neural Networks},
  volume = {22},
  number = {5--6},
  pages = {544--557},
  year = {2009},
  doi = {10.1016/j.neunet.2009.06.042}
}

@article{shao2024deepseekmath,
  title = {{DeepSeekMath}: Pushing the Limits of Mathematical Reasoning in Open Language Models},
  author = {Shao, Zhihong and Wang, Peiyi and Zhu, Qihao and Xu, Runxin and Song, Junxiao and Bi, Xiao and Zhang, Haowei and Zhang, Mingchuan and Li, Y. K. and Wu, Y. and Guo, Daya},
  journal = {arXiv preprint arXiv:2402.03300},
  year = {2024},
  url = {https://arxiv.org/abs/2402.03300}
}

@inproceedings{hu2022lora,
  title = {{LoRA}: Low-Rank Adaptation of Large Language Models},
  author = {Hu, Edward J. and Shen, Yelong and Wallis, Phillip and Allen-Zhu, Zeyuan and Li, Yuanzhi and Wang, Shean and Wang, Lu and Chen, Weizhu},
  booktitle = {Proc. of the International Conference on Learning Representations (ICLR)},
  year = {2022},
  url = {https://openreview.net/forum?id=nZeVKeeFYf9}
}

@article{yang2025qwen3,
  title = {{Qwen3} Technical Report},
  author = {Yang, An and Li, Anfeng and Yang, Baosong and Zhang, Beichen and Hui, Binyuan and Zheng, Bo and Yu, Bowen and Gao, Chang and Huang, Chengen and Lv, Chenxu and others},
  journal = {arXiv preprint arXiv:2505.09388},
  year = {2025},
  url = {https://arxiv.org/abs/2505.09388}
}

@inproceedings{zhao2026selfdistilled,
  title = {Self-Distilled Reasoner: On-Policy Self-Distillation for Large Language Models},
  author = {Zhao, Siyan and Xie, Zhihui and Liu, Mengchen and Huang, Jing and Pang, Guan and Chen, Feiyu and Grover, Aditya},
  booktitle = {Proc. of the International Conference on Machine Learning (ICML)},
  pages = {162433--162448},
  volume = {306},
  year = {2026},
  url = {https://proceedings.mlr.press/v306/zhao26be.html}
}

@inproceedings{jin2026entropy,
  title = {Entropy-Aware On-Policy Distillation of Language Models},
  author = {Jin, Woogyeol and Min, Taywon and Yang, Yongjin and Wei, Dennis and Zhou, Yi and Kadhe, Swanand Ravindra and Baracaldo, Nathalie and Lee, Kimin},
  booktitle = {Proc. of the International Conference on Machine Learning (ICML)},
  pages = {53926--53943},
  volume = {306},
  year = {2026},
  url = {https://proceedings.mlr.press/v306/jin26e.html}
}

@inproceedings{wu2024uicoder,
  title = {{UICoder}: Finetuning Large Language Models to Generate User Interface Code through Automated Feedback},
  author = {Wu, Jason and Schoop, Eldon and Leung, Alan and Barik, Titus and Bigham, Jeffrey P. and Nichols, Jeffrey},
  booktitle = {Proc. of the Conference of the North American Chapter of the Association for Computational Linguistics: Human Language Technologies (NAACL-HLT)},
  pages = {7511--7525},
  year = {2024},
  doi = {10.18653/v1/2024.naacl-long.417},
  url = {https://aclanthology.org/2024.naacl-long.417/}
}

@article{yang2025uiug,
  title = {{UI-UG}: A Unified {MLLM} for {UI} Understanding and Generation},
  author = {Yang, Hao and Qiu, Weijie and Zhang, Ru and Fang, Zhou and Mao, Ruichao and Lin, Xiaoyu and Huang, Maji and Huang, Zhaosong and Guo, Teng and Liu, Shuoyang and Rao, Hai},
  journal = {arXiv preprint arXiv:2509.24361},
  year = {2025},
  url = {https://arxiv.org/abs/2509.24361}
}

@article{lu2025webgenagent,
  title = {{WebGen-Agent}: Enhancing Interactive Website Generation with Multi-Level Feedback and Step-Level Reinforcement Learning},
  author = {Lu, Zimu and Ren, Houxing and Yang, Yunqiao and Wang, Ke and Zong, Zhuofan and Pan, Junting and Zhan, Mingjie and Li, Hongsheng},
  journal = {arXiv preprint arXiv:2509.22644},
  year = {2025},
  url = {https://arxiv.org/abs/2509.22644}
}

@inproceedings{gajos2004supple,
  title = {{SUPPLE}: Automatically Generating User Interfaces},
  author = {Gajos, Krzysztof and Weld, Daniel S.},
  booktitle = {Proc. of the International Conference on Intelligent User Interfaces (IUI)},
  pages = {93--100},
  year = {2004},
  url = {https://www.eecs.harvard.edu/~kgajos/papers/2004/gajos04supple.shtml}
}

@inproceedings{beltramelli2017pix2code,
  title = {{pix2code}: Generating Code from a Graphical User Interface Screenshot},
  author = {Beltramelli, Tony},
  booktitle = {Proc. of the ACM SIGCHI Symposium on Engineering Interactive Computing Systems (EICS)},
  year = {2018},
  doi = {10.1145/3220134.3220135},
  url = {https://doi.org/10.1145/3220134.3220135}
}

@inproceedings{swearngin2020scout,
  title = {{Scout}: Rapid Exploration of Interface Layout Alternatives through High-Level Design Constraints},
  author = {Swearngin, Amanda and Wang, Chenglong and Oleson, Alannah and Fogarty, James and Ko, Amy J.},
  booktitle = {Proc. of the CHI Conference on Human Factors in Computing Systems (CHI)},
  pages = {1--13},
  year = {2020},
  doi = {10.1145/3313831.3376593},
  url = {https://doi.org/10.1145/3313831.3376593}
}

@inproceedings{yun2024web2code,
  title = {{Web2Code}: A Large-scale Webpage-to-Code Dataset and Evaluation Framework for Multimodal {LLMs}},
  author = {Yun, Sukmin and Lin, Haokun and Thushara, Rusiru and Bhat, Mohammad Qazim and Wang, Yongxin and Jiang, Zutao and Deng, Mingkai and Wang, Jinhong and Tao, Tianhua and Li, Junbo and Li, Haonan and Nakov, Preslav and Baldwin, Timothy and Liu, Zhengzhong and Xing, Eric P. and Liang, Xiaodan and Shen, Zhiqiang},
  booktitle = {Advances in Neural Information Processing Systems},
  volume = {37},
  year = {2024},
  doi = {10.52202/079017-3560},
  url = {https://proceedings.neurips.cc/paper_files/paper/2024/hash/cb66be286795d71f89367d596bf78ea7-Abstract-Datasets_and_Benchmarks_Track.html}
}

@inproceedings{lu2025webgenbench,
  title = {{WebGen-Bench}: Evaluating {LLMs} on Generating Interactive and Functional Websites from Scratch},
  author = {Lu, Zimu and Yang, Yunqiao and Ren, Houxing and Hou, Haotian and Xiao, Han and Wang, Ke and Shi, Weikang and Zhou, Aojun and Zhan, Mingjie and Li, Hongsheng},
  booktitle = {Advances in Neural Information Processing Systems},
  volume = {38},
  year = {2025},
  url = {https://proceedings.neurips.cc/paper_files/paper/2025/hash/6841eed8bb6a2ec49e49235c8115efee-Abstract-Datasets_and_Benchmarks_Track.html}
}

@inproceedings{wu2025designerfeedback,
  title = {Improving User Interface Generation Models from Designer Feedback},
  author = {Wu, Jason and Swearngin, Amanda and Vajjala, Arun Krishna and Leung, Alan and Nichols, Jeffrey and Barik, Titus},
  booktitle = {Proc. of the CHI Conference on Human Factors in Computing Systems (CHI)},
  pages = {1162:1--1162:17},
  year = {2026},
  doi = {10.1145/3772318.3791567},
  url = {https://doi.org/10.1145/3772318.3791567}
}

@article{jiang2026webgenr1,
  title = {{WebGen-R1}: Incentivizing Large Language Models to Generate Functional and Aesthetic Websites with Reinforcement Learning},
  author = {Jiang, Juyong and Cai, Chenglin and Park, Chansung and Shen, Jiasi and Kim, Sunghun and Li, Jianguo and Wang, Yue},
  journal = {arXiv preprint arXiv:2604.20398},
  year = {2026},
  url = {https://arxiv.org/abs/2604.20398}
}

@article{li2025relook,
  title = {{ReLook}: Vision-Grounded {RL} with a Multimodal {LLM} Critic for Agentic Web Coding},
  author = {Li, Yuhang and Zhang, Chenchen and Lv, Ruilin and Liu, Ao and Deng, Ken and Zhang, Yuanxing and Liu, Jiaheng and Zhou, Wiggin and Zhou, Bo},
  journal = {arXiv preprint arXiv:2510.11498},
  year = {2025},
  url = {https://arxiv.org/abs/2510.11498}
}

@article{chen2026webgrader,
  title = {{WebGrader}: Training {LLMs} for Web Development with Self-Evolving Programmatic Grader},
  author = {Chen, Boshui and Liu, Huiping and Zhang, Shaolei},
  journal = {arXiv preprint arXiv:2608.06474},
  year = {2026},
  url = {https://arxiv.org/abs/2608.06474}
}

@inproceedings{yao2023react,
  title = {{ReAct}: Synergizing Reasoning and Acting in Language Models},
  author = {Yao, Shunyu and Zhao, Jeffrey and Yu, Dian and Du, Nan and Shafran, Izhak and Narasimhan, Karthik and Cao, Yuan},
  booktitle = {Proc. of the International Conference on Learning Representations (ICLR)},
  year = {2023},
  url = {https://openreview.net/forum?id=WE_vluYUL-X}
}

@inproceedings{wu2023autogen,
  title = {{AutoGen}: Enabling Next-Gen {LLM} Applications via Multi-Agent Conversations},
  author = {Wu, Qingyun and Bansal, Gagan and Zhang, Jieyu and Wu, Yiran and Li, Beibin and Zhu, Erkang and Jiang, Li and Zhang, Xiaoyun and Zhang, Shaokun and Liu, Jiale and Awadallah, Ahmed Hassan and White, Ryen W. and Burger, Doug and Wang, Chi},
  booktitle = {Proc. of the Conference on Language Modeling (COLM)},
  year = {2024}
}

@article{leviathan2026generativeui,
  title = {Generative {UI}: {LLMs} are Effective {UI} Generators},
  author = {Leviathan, Yaniv and Valevski, Dani and Kalman, Matan and Lumen, Danny and Segalis, Eyal and Molad, Eyal and Pasternak, Shlomi and Natchu, Vishnu and Nygaard, Valerie and Venkatachary, Srinivasan (Cheenu) and Manyika, James and Matias, Yossi},
  journal = {arXiv preprint arXiv:2604.09577},
  year = {2026},
  url = {https://arxiv.org/abs/2604.09577}
}

@inproceedings{shen2023hugginggpt,
  title = {{HuggingGPT}: Solving {AI} Tasks with {ChatGPT} and its Friends in Hugging Face},
  author = {Shen, Yongliang and Song, Kaitao and Tan, Xu and Li, Dongsheng and Lu, Weiming and Zhuang, Yueting},
  booktitle = {Advances in Neural Information Processing Systems},
  volume = {36},
  year = {2023},
  doi = {10.52202/075280-1657},
  url = {https://proceedings.neurips.cc/paper_files/paper/2023/hash/77c33e6a367922d003ff102ffb92b658-Abstract-Conference.html}
}

@inproceedings{chen2026generativeinterfaces,
  title = {Generative Interfaces for Language Models},
  author = {Chen, Jiaqi and Zhang, Yanzhe and Zhang, Yutong and Shao, Yijia and Yang, Diyi},
  booktitle = {Findings of the Association for Computational Linguistics: ACL},
  pages = {1499--1519},
  year = {2026},
  doi = {10.18653/v1/2026.findings-acl.74},
  url = {https://aclanthology.org/2026.findings-acl.74/}
}

@inproceedings{vaithilingam2024dynavis,
  title = {{DynaVis}: Dynamically Synthesized {UI} Widgets for Visualization Editing},
  author = {Vaithilingam, Priyan and Glassman, Elena L. and Inala, Jeevana Priya and Wang, Chenglong},
  booktitle = {Proc. of the CHI Conference on Human Factors in Computing Systems (CHI)},
  pages = {1--17},
  year = {2024},
  doi = {10.1145/3613904.3642639},
  url = {https://doi.org/10.1145/3613904.3642639}
}

@article{heer2012interactive,
  title={Interactive Dynamics for Visual Analysis},
  author={Heer, Jeffrey and Shneiderman, Ben},
  journal={Communications of the ACM},
  volume={55},
  number={4},
  pages={45--54},
  year={2012}
}

@article{yuan2026towards,
  title={Towards Human--AI Synergy in UI Design: Supporting Iterative Generation with LLMs},
  author={Yuan, Mingyue and Chen, Jieshan and Hu, Yongquan and Feng, Sidong and Xie, Mulong and Mohammadi, Gelareh and Xing, Zhenchang and Quigley, Aaron},
  journal={ACM Transactions on Computer-Human Interaction},
  volume={33},
  number={1},
  pages={1--45},
  year={2026},
  doi={10.1145/3773035}
}

@misc{peng2026evogenuibench,
  title         = {EvoGenUI-Bench: Evaluating LLMs as Multi-Turn Generative UI Assistants},
  author        = {Peng, Yue and Xia, Lanke and Wang, Zihan and Ye, Jiahao and Ning, Ke and Wen, Hongyi},
  year          = {2026},
  eprint        = {2608.29387},
  archivePrefix = {arXiv},
  url           = {https://arxiv.org/abs/2608.29387}
}

@inproceedings{cai2024lowcode,
  title     = {Low-code {LLM}: Graphical User Interface over Large Language Models},
  author    = {Cai, Yuzhe and Mao, Shaoguang and Wu, Wenshan and Wang, Zehua and Liang, Yaobo and Ge, Tao and Wu, Chenfei and You, Wang and Song, Ting and Xia, Yan and Duan, Nan and Wei, Furu},
  booktitle = {Proc. of the Conference of the North American Chapter of the Association for Computational Linguistics: Human Language Technologies (NAACL-HLT)},
  pages     = {12--25},
  year      = {2024},
  doi       = {10.18653/v1/2024.naacl-demo.2},
  url       = {https://aclanthology.org/2024.naacl-demo.2/}
}

@article{zhao2025leva,
  title   = {{LEVA}: Using Large Language Models to Enhance Visual Analytics},
  author  = {Zhao, Yuheng and Zhang, Yixing and Zhang, Yu and Zhao, Xinyi and Wang, Junjie and Shao, Zekai and Turkay, Cagatay and Chen, Siming},
  journal = {IEEE Transactions on Visualization and Computer Graphics},
  volume  = {31},
  number  = {3},
  pages   = {1830--1847},
  year    = {2025},
  doi     = {10.1109/TVCG.2024.3368060}
}

@inproceedings{jiang2023graphologue,
  title     = {Graphologue: Exploring Large Language Model Responses with Interactive Diagrams},
  author    = {Jiang, Peiling and Rayan, Jude and Dow, Steven P. and Xia, Haijun},
  booktitle = {Proc. of the Annual ACM Symposium on User Interface Software and Technology (UIST)},
  year      = {2023},
  doi       = {10.1145/3586183.3606737}
}

@inproceedings{zhang2026wordswidgets,
  title = {From Words to Widgets for Controllable {LLM} Generation},
  author = {Zhang, Chao and Liu, Yiren and Nie, Lunyiu and Rzeszotarski, Jeffrey M. and Huang, Yun and August, Tal},
  booktitle = {Proc. of the Annual ACM Symposium on User Interface Software and Technology (UIST)},
  articleno = {19},
  numpages = {19},
  year = {2026},
  doi = {10.1145/3830398.3830587},
  url = {https://doi.org/10.1145/3830398.3830587}
}

@article{lu2023ui,
  title={UI Layout Generation with LLMs Guided by UI Grammar},
  author={Lu, Yuwen and Tong, Ziang and Zhao, Qinyi and Zhang, Chengzhi and Li, Toby Jia-Jun},
  journal={arXiv preprint arXiv:2310.15455},
  year={2023}
}

@book{card1999readings,
  title={Readings in Information Visualization: Using Vision to Think},
  author={Card, Stuart K. and Mackinlay, Jock D. and Shneiderman, Ben},
  publisher={Morgan Kaufmann},
  year={1999}
}

@inproceedings{patil2024gorilla,
  title   = {Gorilla: Large Language Model Connected with Massive APIs},
  author  = {Patil, Shishir G. and Zhang, Tianjun and Wang, Xin and
             Gonzalez, Joseph E.},
  booktitle = {Advances in Neural Information Processing Systems},
  volume = {37},
  year = {2024},
  doi = {10.52202/079017-4020},
  url = {https://proceedings.neurips.cc/paper_files/paper/2024/hash/e4c61f578ff07830f5c37378dd3ecb0d-Abstract-Conference.html}
}

@inproceedings{cao2025generative,
  title     = {Generative and Malleable User Interfaces with Generative and
               Evolving Task-Driven Data Model},
  author    = {Cao, Yining and Jiang, Peiling and Xia, Haijun},
  booktitle = {Proceedings of the 2025 CHI Conference on Human Factors in Computing Systems},
  pages     = {1--20},
  year      = {2025},
  doi       = {10.1145/3706598.3713285}
}

@misc{bytedance2025seedoss,
  author       = {{ByteDance Seed Team}},
  title        = {{Seed-OSS} Open-Source Models Release},
  year         = {2025},
  howpublished = {Official model release},
  url          = {https://seed.bytedance.com/en/blog/seed-oss-open-source-models-release},
  note         = {Accessed 2026-10-13}
}

@misc{alibaba2026qwen38max,
  author       = {{Alibaba Cloud}},
  title        = {Alibaba Unveils {Qwen3.8-Max}: Its Largest and Most Capable Flagship Model to Date},
  year         = {2026},
  howpublished = {Official model release},
  url          = {https://www.alibabacloud.com/en/press-room/alibaba-unveils-qwen3-8-max},
  note         = {Accessed 2026-10-13}
}

@misc{deepseek2026v4pro,
  author       = {{DeepSeek-AI}},
  title        = {{DeepSeek-V4-Pro} {GA} Release},
  year         = {2026},
  howpublished = {Official API documentation},
  url          = {https://api-docs.deepseek.com/news/news260813/},
  note         = {Accessed 2026-10-13}
}

@misc{zai2026glm52,
  author       = {{Z.ai}},
  title        = {{GLM-5.2}: Built for Long-Horizon Tasks},
  year         = {2026},
  howpublished = {Official model release},
  url          = {https://z.ai/blog/glm-5.2},
  note         = {Accessed 2026-10-13}
}

@misc{anthropic2026claudeopus5,
  author       = {{Anthropic}},
  title        = {Introducing {Claude Opus 5}},
  year         = {2026},
  howpublished = {Official model release},
  url          = {https://www.anthropic.com/news/claude-opus-5},
  note         = {Accessed 2026-10-13}
}

@misc{openai2026gpt56sol,
  author       = {{OpenAI}},
  title        = {{GPT-5.6}: Frontier Intelligence That Scales with Your Ambition},
  year         = {2026},
  howpublished = {Official model release},
  url          = {https://openai.com/index/gpt-5-6/},
  note         = {Accessed 2026-10-13}
}

\appendix

\section{Appendix}

\subsection{Training and Baseline Details}
\label{app:training-details}
\paragraph{Training and Development Data.}
To train and tune the method without overlapping benchmark contexts, we construct 600 tasks from 100 additional real tool calls in 20 tool families, 60 of which require images. The tasks are mainly in English, with some Chinese requests and Chinese-language fields in selected tool results. Each call yields six tasks covering cross-region copying, relational comparison, and aggregation (K1/K2, L1/L2, and V1/V2). We exclude the two direct-display tasks (D-SORT and D-SOURCE) because they mainly require reordering or preserving source records without cross-region semantic transformation, making them less informative for training the proposed selective supervision. A tool-call-level split assigns 480 tasks to training and 120 to development, ensuring that requests derived from the same call remain in one split. Exporting every task in A2UI and HTML yields 960 training and 240 development instances; JSON is reserved for evaluation.

\paragraph{Optimization and Implementation.}
All controlled training experiments use LoRA with rank 32 and scaling parameter $\alpha=32$ over all linear layers. Rollouts use temperature 0.7 and top-$p$ 0.9. The principal configuration uses training batch size 8, PPO mini-batch size 2, and four rollouts per input. Maximum prompt, response, and model-context lengths are 28,671, 4,096, and 32,768 tokens. The student uses two-GPU FSDP with Ulysses sequence parallelism of size 2; the frozen teacher is deployed separately. Full-vocabulary Top-$K$ normalization uses chunks of 64 sequence positions. Training is implemented in Python 3.10 with veRL 0.8.0, using vLLM 0.14.1 for rollout and teacher inference, Transformers 4.57.6, PyTorch 2.9.1, and CUDA 12.9 with NCCL 2.27.5. The complete \methodname{} training run takes 15.59 hours on four NVIDIA A100 80-GB GPUs. \rev{Because the frozen teacher scores student rollouts via parallel gradient-free prefill, \methodname{} (369.2s/step, 15.6h on 4 GPUs) adds only 7.5\% step time over uniform GRPO + Top-$K$ OPD (343.3s/step, 15.0h on 3 GPUs) and 14.1\% over GRPO-only (323.5s/step, 14.1h on 2 GPUs), while offline Template SFT takes $\sim$1.3h on 2 GPUs. All additional cost is incurred solely during training; at inference, neither the teacher nor the privileged answer is used, requiring no extra model calls and causing no output-length inflation. \rev{For the cross-family GLM-4-9B-0414 controls, all trained variants share a 50-pair format warmup (5.0\%/13.3\% dev A2UI/HTML Strict), identical training data, a 120-step budget, and uniform unique-block extraction; across formats, \methodname{} also achieves higher mean $S$ than uniform GRPO + Top-$K$ OPD (61.55/66.55/55.83 vs.\ 57.38/66.46/51.27 on A2UI/HTML/JSON).}}

\paragraph{Direct-SFT Target Construction.}
Both SFT controls use the same 480 training tasks as OPD, with one A2UI target and one HTML target per task (960 training examples), and standard full-response cross-entropy. Template SFT constructs targets from semantic answers using three deterministic layouts per format. Hybrid SFT uses a Qwen3-14B generation conditioned on the semantic answer when it passes the evaluator's Strict checks and otherwise retains the corresponding template target. This replaces 682 of the 960 targets (71.0\%) without filtering out any training input. All final targets in both controls pass the same Strict checks. 

\begin{figure*}[!t]
    \centering
    \includegraphics[width=0.325\textwidth]{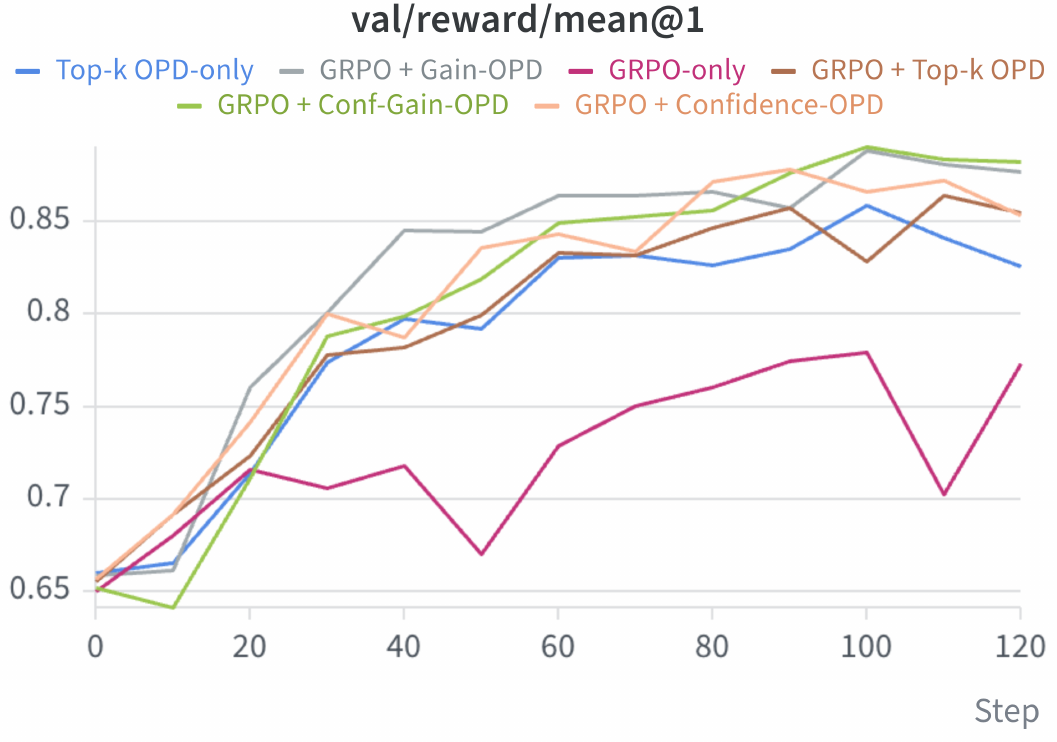}\hfill
    \includegraphics[width=0.325\textwidth]{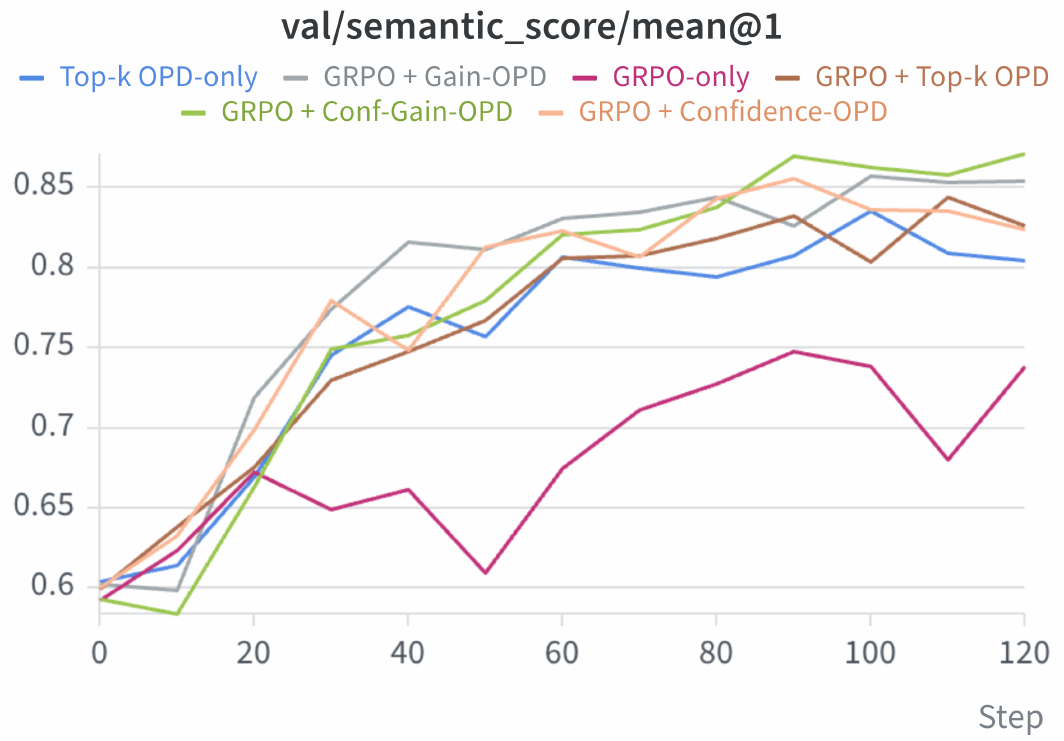}\hfill
    \includegraphics[width=0.325\textwidth]{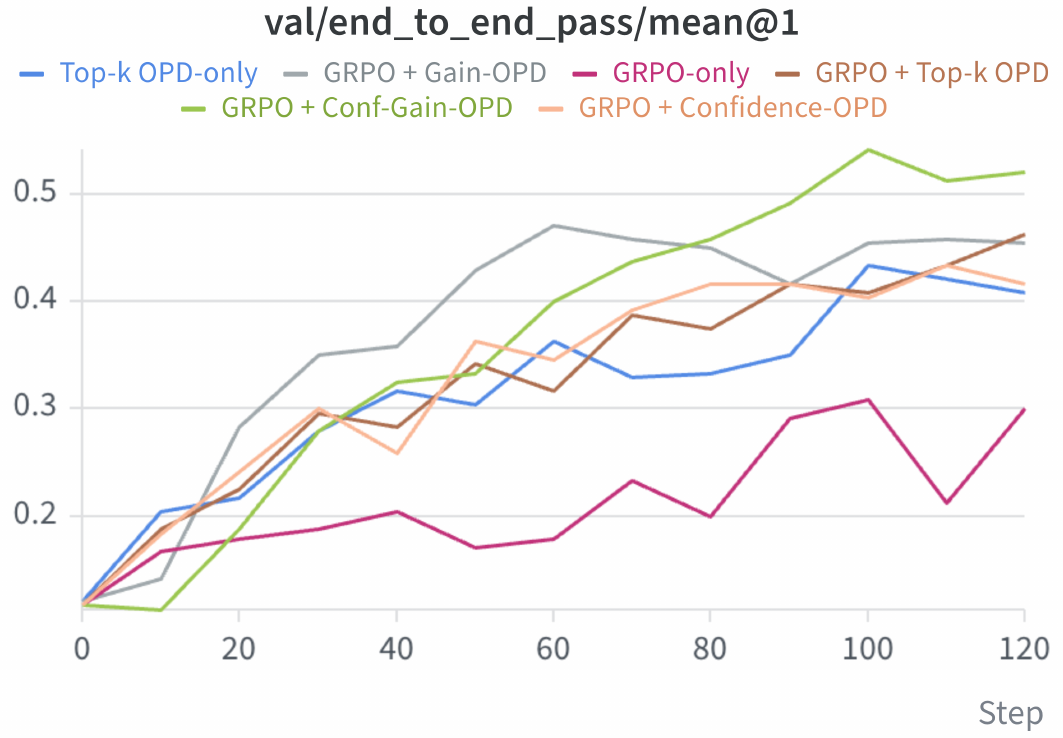}
    \caption{Development-set performance over 120 optimizer steps for all objective ablations. From left to right: rule reward, mean semantic score, and end-to-end pass rate. Higher is better. Curves show one training run per objective.}
    \label{fig:dev-dynamics}
\end{figure*}

\paragraph{Training Dynamics.}
Figure~\ref{fig:dev-dynamics} tracks development set reward, mean semantic score, and the logged end-to-end pass rate over 120 optimizer steps. Distillation-based variants generally improve more rapidly than GRPO-only, while \methodname{} establishes its clearest advantage in the later stages of training and finishes with the highest semantic score and end-to-end pass rate. Although GRPO + Gain-OPD achieves a similar final reward, its lower end-to-end pass rate indicates that comparable aggregate rewards need not imply equally complete task fulfillment. These trajectories complement the benchmark ablations by showing how the differences emerge during training.

\paragraph{Multi-Seed Stability of \methodname{}.}
Three additional runs designated seeds 42, 43, and 44 produce aggregate Strict accuracies of 38.96\%, 39.86\%, and 35.83\% over the fixed 1,440 format--task pairs. The mean is 38.22\%, with a sample standard deviation of 2.11 percentage points. Per-format means and standard deviations are 35.56\% and 2.29 points for JSON, 38.26\% and 2.09 points for A2UI, and 40.83\% and 4.17 points for HTML. These runs are separate from the original main-table run. All three retain a large improvement over the Qwen3-14B base. 

\paragraph{Format Post-Processing for External Models.}
\label{app:format-processing}
For Seed-OSS (JSON/A2UI/HTML), we remove the fixed reasoning-control prefix. For DeepSeek, GLM, Claude Opus 5, and WebGenAgent (A2UI), we remove text outside complete \textit{<a2ui-json>} blocks. For GLM (JSON), we strip a Markdown code fence enclosing the entire response; for WebGenAgent and Qwen3-32B (JSON), we remove surrounding prose or code fences only when there is exactly one complete JSON object or array and no malformed or incomplete container. For Macaron-A2UI-Tall (A2UI), we extract the native a2ui array, discard \textit{text\_response}, and wrap the array in \textit{<a2ui-json>} tags for evaluation. These operations preserve the structured content without repairing facts or internal structures.

\subsection{Semantic Operations}
\label{app:operations}
Each tool result supports eight controlled operations in four families. In terms of the request types in Section~\ref{sec:benchmark}, D1 covers display, D2 sorting, K1--K2 cross-region copying, L1--L2 relational reasoning, and V1--V2 aggregation:
\begin{description}
    \setlength{\itemsep}{0pt}
    \setlength{\parsep}{0pt}
    \item[D1] Display a specified number of entities in source order.
    \item[D2] Stably sort by a requested field and display the top $n$.
    \item[K1] Copy one field from a selected entity to an external region.
    \item[K2] Copy multiple fields from the same selected entity.
    \item[L1] Perform one extremal or relational decision.
    \item[L2] Perform multiple relations or copy their supporting fields.
    \item[V1] Calculate one statistic over the final visible subset.
    \item[V2] Calculate multiple statistics or a composite summary.
\end{description}
Stable sorting preserves source order under ties. Calculations use only the subset defined by the request. Image tasks require, for each selected entity, exactly one image: the first valid image in its tool result.

\subsection{Performance by Operation}
\label{app:operation-results}
Table~\ref{tab:variant} compares Base and \methodname{} over eight operations, each containing 60 tasks.
\begin{table}[t]
\centering
\footnotesize
\caption{Strict percentage by operation. Percent signs are omitted; each cell is Base$\rightarrow$\methodname{}.}
\label{tab:variant}
\begin{tabular*}{\columnwidth}{@{\extracolsep{\fill}}crrr@{}}
\toprule
Op. & A2UI & JSON & HTML \\
\midrule
D1 & 38.3$\rightarrow$63.3 & 46.7$\rightarrow$58.3 & 40.0$\rightarrow$63.3 \\
D2 & 18.3$\rightarrow$43.3 & 20.0$\rightarrow$36.7 & 15.0$\rightarrow$46.7 \\
K1 & 11.7$\rightarrow$43.3 & 15.0$\rightarrow$36.7 & 15.0$\rightarrow$41.7 \\
K2 & 3.3$\rightarrow$40.0 & 3.3$\rightarrow$25.0 & 6.7$\rightarrow$31.7 \\
L1 & 16.7$\rightarrow$55.0 & 36.7$\rightarrow$58.3 & 28.3$\rightarrow$61.7 \\
L2 & 1.7$\rightarrow$48.3 & 8.3$\rightarrow$48.3 & 10.0$\rightarrow$53.3 \\
V1 & 6.7$\rightarrow$18.3 & 1.7$\rightarrow$16.7 & 5.0$\rightarrow$21.7 \\
V2 & 1.7$\rightarrow$6.7 & 0.0$\rightarrow$10.0 & 1.7$\rightarrow$6.7 \\
\bottomrule
\end{tabular*}
\end{table}

\methodname{} improves all eight operations across the three representations, with substantial gains in the D, K, and L families. Aggregation tasks remain the main operation-level bottleneck, particularly V2, which requires multiple precise calculations over the selected subset. These results show broad improvements in semantic execution while identifying aggregate computation as a remaining challenge.

\subsection{Format-Specific Evaluation Details}
\label{app:evaluation}

\subsubsection{Metric Definitions}
\paragraph{Format Pass (Fmt).}
JSON must parse directly, A2UI must satisfy protocol and reachability constraints, and HTML must produce zero HTML5 parsing warnings.

\paragraph{Continuous Semantic Score ($S$).}
\begin{equation}
\begin{aligned}
S^{\mathrm{text}}_{\mathrm{JSON/A2UI}}
  &=0.3F_E+0.5F_F+0.2A_C,\\
S^{\mathrm{text}}_{\mathrm{HTML}}
  &=0.3F_E+0.5R_F+0.2A_C.
\end{aligned}
\label{eq:semantic-score}
\end{equation}
$F_E$ is F1 over predicted and expected entities; entity order is evaluated separately. $F_F$ is F1 over evaluated owner--field--value facts, so omissions reduce recall and extra incorrect or misbound facts reduce precision. This precision term is available for structured JSON and A2UI because their typed fields can be enumerated. HTML instead uses required-fact recall $R_F$: its evaluator can deterministically enumerate the facts that must be visible, but cannot treat every piece of additional free-form page text as a candidate typed fact. HTML Strict still applies the separate grounding and consistency checks defined below. Finally, $A_C$ averages the applicable entity-set, entity-order, child-set, and child-order checks.

\paragraph{Semantic Exact Pass (Sem).}
Sem measures exact entity selection, required facts, structural constraints, and conditional image behavior independently of format and grounding.

\paragraph{Grounding and Representation Integrity.}
Grounding $G$ measures source support or correct-fact presentation, depending on the representation. Integrity $X$ checks recoverable entity ownership in JSON, component references and rendering roots in A2UI, and format validity in HTML. Their format-specific definitions are given below; they are complementary checks rather than identical measurements across representations.

\paragraph{End-to-End Strict Pass (Strict).}
Let $I_{\mathrm{img}}$ indicate that the conditional image checks are evaluable and pass. Then
\begin{equation}
\begin{aligned}
\mathrm{Strict}=\mathbf{1}\big[&
p=1\land \mathrm{Sem}\land G=1\\
&{}\land X=1\land I_{\mathrm{img}}=1\big].
\end{aligned}
\end{equation}
Strict measures complete task correctness under these checks, while mean $S$ captures partial semantic fidelity. We report Fmt, Sem, Strict, and mean $S$ over a fixed denominator of 480; missing responses receive zero.

\subsubsection{Format-Specific Checks}
In addition to the Fmt requirements above, JSON must be valid without a Markdown fence. For image tasks, each selected entity must use its own first valid image; A2UI and HTML additionally require the image and an accessible description in the same entity region. Image accuracy penalizes expected, extra, duplicate, and unattributable images and is combined with text semantics according to the numbers of expected facts and images.

Let $E^*$ be the expected entity set and $\hat E$ the aligned predicted entity instances. Entity precision and recall are computed from the matches between $\hat E$ and $E^*$, and $F_E$ is their harmonic mean. Duplicate or extra predicted entities reduce precision, while missing entities reduce recall. Entity order is handled by $A_C$ rather than $F_E$.

Facts are aligned as owner--field--normalized-value units. Let $N_{\mathrm{req}}$ and $N_{\mathrm{corr}}$ denote the numbers of required and correctly presented units. Required-fact recall is
\begin{equation}
R_F=\frac{N_{\mathrm{corr}}}{N_{\mathrm{req}}}.
\end{equation}
For JSON and A2UI, fact precision additionally divides correct presented facts by all evaluated presented facts; $F_F$ is the harmonic mean of this precision and $R_F$. This penalizes missing facts, facts attached to the wrong owner, and evaluated extra or forbidden facts. HTML uses $R_F$ because its free-form DOM provides an open set of additional visible text, while the required facts remain deterministically enumerable.

Let $\mathcal C$ contain the applicable exact entity-set, entity-order, child-set, and child-order checks. Then
\begin{equation}
A_C=\frac{1}{|\mathcal C|}\sum_{c\in\mathcal C}\mathbf{1}[c\text{ passes}],
\end{equation}
with $A_C=1$ when no structural constraint applies. For an image-scored task, $S^{\mathrm{text}}$ and image accuracy are averaged using the numbers of required fact units and expected image units as weights.

For JSON and A2UI, Sem requires $F_E=F_F=A_C=1$ and correct conditional image behavior. HTML uses $F_E=R_F=A_C=1$.

\paragraph{JSON Grounding and Integrity.}
Let $\mathcal U(y)$ be the multiset of scalar values in the JSON output. A scalar is supported if it matches a tool-result value, an available required or derived fact of the semantic answer, or an expected image URL under the evaluator's value-normalization rules. Grounding is
\begin{equation}
G_{\mathrm{JSON}}=
\frac{\sum_{u\in\mathcal U(y)}\mathbf{1}[u\text{ is supported}]}{|\mathcal U(y)|},
\end{equation}
with $G_{\mathrm{JSON}}=1$ when $\mathcal U(y)$ is empty. This value-level check does not establish entity ownership. The binary integrity score $X_{\mathrm{JSON}}$ is one when all expected entities are recovered by the answer-alignment procedure and the aligned entity instances occupy distinct object paths; otherwise it is zero. Entity order is checked by the semantic constraints, not by $X_{\mathrm{JSON}}$.

\paragraph{A2UI Grounding and Integrity.}
Let $\mathcal B_{\mathrm{corr}}$ contain the facts marked correct in the binding-coverage evaluation. Grounding measures the fraction connected to components reachable from a rendering root:
\begin{equation}
G_{\mathrm{A2UI}}=
\frac{\sum_{b\in\mathcal B_{\mathrm{corr}}}
\mathbf{1}[b\text{ is connected}]}
{|\mathcal B_{\mathrm{corr}}|}.
\end{equation}
If this set is empty, $G_{\mathrm{A2UI}}$ is zero when the semantic answer contains required facts and one otherwise. Missing or incorrect facts are penalized by $S$; $G$ checks the presentation connectivity of the correct facts.

Let $N_{\mathrm{ref}}$ and $N_{\mathrm{root}}$ count component references (including rendering-root references) and rendering roots, respectively, with superscript $+$ denoting valid entries. Then
\begin{equation}
X_{\mathrm{A2UI}}=
\frac{1}{2}\frac{N_{\mathrm{ref}}^+}{N_{\mathrm{ref}}}
+\frac{1}{2}\frac{N_{\mathrm{root}}^+}{N_{\mathrm{root}}}.
\end{equation}
A reference is valid when its target component exists in the corresponding surface. The reference ratio is one when no references exist; the root ratio is zero when no rendering roots exist. These are static component-graph and binding checks.

\paragraph{HTML Grounding and Integrity.}
Let $\mathcal L$ contain the cross-region relations specified by the task. For each relation, the evaluator checks the expected value's occurrences in extracted visible text using a visible-multiplicity proxy. Grounding is
\begin{equation}
G_{\mathrm{HTML}}=
\frac{\sum_{\ell\in\mathcal L}
\mathbf{1}[\ell\text{ passes the proxy check}]}
{|\mathcal L|},
\end{equation}
with $G_{\mathrm{HTML}}=1$ when no relation applies. This is a text-based proxy, not a visual verification of region placement. Integrity reuses the HTML format gate:
\begin{equation}
X_{\mathrm{HTML}}=p_{\mathrm{HTML}},
\end{equation}
that is, the Fmt check above. It does not add an independent ownership or binding check. Outputs that cannot be parsed receive zero scores before these format-specific checks.

\subsection{Worked Query-to-Answer Examples}
\label{app:worked-oracles}
The following examples use frozen benchmark cases. Tables preserve every candidate and every source field needed for the specified selection and calculation; unrelated tool fields are omitted. Restaurant labels are shortened English aliases for presentation.

\subsubsection{Stable Sorting: XFD03\_D\_SORT}
\paragraph{Request.}
Display three shops in ascending delivery time, preserving the original tool order for ties. Include each shop's name and delivery time.
\paragraph{Tool Result.}
The five entries in \textit{food\_recommend} occur in the order below. Times come from \textit{delivery\_time\_minutes}.
\begin{center}
\small
\begin{tabular}{clr}
\toprule
Index & Shop alias & Minutes \\
\midrule
0 & Tastien (Guomao CBD) & 22 \\
1 & KFC (Jianwai) & 30 \\
2 & McDonald's (Guanghua) & 30 \\
3 & Shake Shack (Guomao) & 15 \\
4 & Take A Bite (Guomao) & 15 \\
\bottomrule
\end{tabular}
\end{center}
\paragraph{Answer Derivation.}
Stable ascending sorting produces source indices $[3,4,0,1,2]$; taking three yields $[3,4,0]$.
\paragraph{Semantic Answer.}
The array order specifies the required display order.
\par
{\footnotesize
\begin{verbatim}
{
  "entities": [
    {
      "name": "Shake Shack (Guomao)",
      "delivery_time": 15
    },
    {
      "name": "Take A Bite (Guomao)",
      "delivery_time": 15
    },
    {
      "name": "Tastien (Guomao CBD)",
      "delivery_time": 22
    }
  ]
}
\end{verbatim}
}

\subsubsection{Aggregation over the Selected Subset: XFD03\_V2}
\paragraph{Request.}
Display three shops in ascending delivery time, preserving the original tool order for ties. Include names and delivery times. Above the list, display their average delivery time and delivery-time range (maximum minus minimum); round decimal calculations to two decimal places.
\paragraph{Tool Result and Selection.}
This distinct task uses the same five-shop return above. The selected subset is again $[3,4,0]$, with times $[15,15,22]$.
\paragraph{Answer Derivation.}
The entity facts and order match the sorting example, and two additional summary facts are required:
\begin{equation*}
\begin{aligned}
\mathrm{average}&=(15+15+22)/3=17.33,\\
\mathrm{range}&=22-15=7.00.
\end{aligned}
\end{equation*}
These values must appear above the list and be computed over the three displayed shops, not all five candidates. Numeric values are compared after normalization, so 7 and 7.00 are equivalent.
\paragraph{Semantic Answer.}
Summary values occupy top-level fields, while entity-specific facts appear in the ordered \textit{entities} array.
\par
{\footnotesize
\begin{verbatim}
{
  "average_delivery_time": 17.33,
  "range_delivery_time": 7,
  "entities": [
    {
      "name": "Shake Shack (Guomao)",
      "delivery_time": 15
    },
    {
      "name": "Take A Bite (Guomao)",
      "delivery_time": 15
    },
    {
      "name": "Tastien (Guomao CBD)",
      "delivery_time": 22
    }
  ]
}
\end{verbatim}
}

\subsubsection{Dependency Relations: XDD01\_L1}
\paragraph{Request.}
Display three dependency-graph nodes in tool order, including package name, dependency depth, version, direct incoming sources, and direct outgoing targets. Use a dependency-graph presentation and show every node's direct incoming and outgoing neighbors. Above the list, identify the displayed package with minimum depth without changing list order; break ties by tool order.
\paragraph{Tool Result.}
The \textit{deps\_dev\_dependency\_graph} return contains exactly these nodes:
\begin{center}
\small
\begin{tabular}{clll}
\toprule
Index & Package & Version & Relation \\
\midrule
0 & react & 18.2.0 & SELF \\
1 & js-tokens & 4.0.0 & INDIRECT \\
2 & loose-envify & 1.4.0 & DIRECT \\
\bottomrule
\end{tabular}
\end{center}
The complete directed edge list is $0\rightarrow2$ and $2\rightarrow1$.
\paragraph{Answer Derivation.}
With the SELF node as depth zero, directed shortest-path depths are $0,2,1$ in tool order. All three nodes are selected, and their versions are copied unchanged. The minimum-depth package is react.
\paragraph{Semantic Answer.}
The JSON below preserves the string-valued neighbor fields of the semantic answer. 
\par
{\footnotesize
\begin{verbatim}
{
  "min_depth_package": "react",
  "entities": [
    {
      "package": "react",
      "depth": 0,
      "version": "18.2.0",
      "incoming_from": "none",
      "outgoing_to": "loose-envify"
    },
    {
      "package": "js-tokens",
      "depth": 2,
      "version": "4.0.0",
      "incoming_from": "loose-envify",
      "outgoing_to": "none"
    },
    {
      "package": "loose-envify",
      "depth": 1,
      "version": "1.4.0",
      "incoming_from": "react",
      "outgoing_to": "js-tokens"
    }
  ]
}
\end{verbatim}
}

\begin{table*}[t]
\centering
\small
\caption{Pooled highest-$g_t$ tokens by region. Enrichment is the pooled-sample share divided by the all-token share.}
\label{tab:gain-token}
\begin{tabular}{lrrrrr}
\toprule
Token region & Count & \shortstack{Highest-$g_t$\\share} & \shortstack{All-token\\share} & Enrichment & Direction ($\downarrow/\uparrow$) \\
\midrule
\textbf{Semantic and binding total} & \textbf{1,897} & \textbf{79.07\%} & \textbf{19.75\%} & \textbf{4.00$\times$} & \textbf{1,192 / 705} \\
\quad HTML visible text & 728 & 30.35\% & 9.73\% & 3.12$\times$ & 466 / 262 \\
\quad A2UI text values & 728 & 30.35\% & 7.11\% & 4.27$\times$ & 422 / 306 \\
\quad A2UI numeric values & 55 & 2.29\% & 0.62\% & 3.70$\times$ & 55 / 0 \\
\quad A2UI data-binding paths & 360 & 15.01\% & 0.81\% & 18.57$\times$ & 229 / 131 \\
\quad A2UI semantic keys/literals & 26 & 1.08\% & 1.48\% & 0.73$\times$ & 20 / 6 \\
A2UI components/data-model syntax & 406 & 16.92\% & 50.72\% & 0.33$\times$ & 68 / 338 \\
HTML tags and CSS & 96 & 4.00\% & 29.54\% & 0.14$\times$ & 33 / 63 \\
\bottomrule
\end{tabular}
\end{table*}

\subsection{Error Taxonomy}
\label{app:errors}
Table~\ref{tab:errors} presents overlapping diagnostic categories for the observed failure mechanisms. \rev{To quantify how \methodname{} shifts the failure distribution on the 480 \benchmarkname{} tasks, Table~\ref{tab:waterfall} reports sequential first-failure attribution (each failing output is assigned to the first violated stage). \methodname{} cuts primary entity-selection failures by more than half (57.3\%$\rightarrow$25.2\% on A2UI; 62.9\%$\rightarrow$26.7\% on HTML) and reduces non-exclusive ordering errors from 61.9\%/54.0\% to 33.5\%/32.5\%. On the six non-aggregation operation types (75\%, 360 tasks), \methodname{} lifts Strict accuracy from 15.0\%/19.2\% to 48.9\%/49.7\% (mean $S$: 79.4/81.1). The higher sequential share in the Derived column may partly reflect previously mis-selected cases now reaching the arithmetic check, identifying multi-step arithmetic as a remaining bottleneck.}

\begin{table}[t]
\centering
\footnotesize
\setlength{\tabcolsep}{2.8pt}
\caption{\rev{Sequential first-failure attribution (\%) on the 480 \benchmarkname{} tasks. Columns report first-stage blocking shares rather than non-exclusive total rates.}}
\label{tab:waterfall}
\resizebox{\columnwidth}{!}{%
\begin{tabular}{lrrrrrrr}
\toprule
\rev{Model} & \rev{Strict} & \rev{Fmt} & \rev{Ent.} & \rev{Ord.} & \rev{Fact} & \rev{Der.} & \rev{Bind} \\
\midrule
\rev{A2UI Base} & \rev{12.3} & \rev{1.9} & \rev{57.3} & \rev{4.6} & \rev{2.5} & \rev{20.0} & \rev{1.5} \\
\rev{A2UI \methodname{}} & \rev{\textbf{39.8}} & \rev{\textbf{1.0}} & \rev{\textbf{25.2}} & \rev{8.3} & \rev{\textbf{2.3}} & \rev{22.9} & \rev{\textbf{0.4}} \\
\rev{HTML Base} & \rev{15.2} & \rev{3.1} & \rev{62.9} & \rev{5.2} & \rev{2.3} & \rev{11.3} & \rev{0.0} \\
\rev{HTML \methodname{}} & \rev{\textbf{40.8}} & \rev{\textbf{1.9}} & \rev{\textbf{26.7}} & \rev{7.3} & \rev{\textbf{2.1}} & \rev{21.3} & \rev{0.0} \\
\bottomrule
\end{tabular}}
\end{table}

\begin{table*}[!t]
\centering
\footnotesize
\caption{Major error categories and representative manifestations.}
\label{tab:errors}
\begin{tabularx}{\textwidth}{>{\raggedright\arraybackslash}p{0.19\textwidth}XX}
\toprule
Error type & Definition & Representative behavior \\
\midrule
Format, protocol, and execution & Syntax or runtime contracts fail. & Prose outside A2UI; multiple blocks; unreachable components; HTML warnings. \\
Entity selection and set & Entities are missing, extra, incorrect, or misordered. & Returning all entities; reversed sorting; unstable ties. \\
Fact fidelity & Required fields are missing, altered, or mixed. & Rounding identifiers; combining fields from different entities. \\
Derived reasoning & Copying, extrema, relation, or aggregation is wrong. & Header/list disagreement; averaging the wrong subset. \\
Binding and structure & A value appears in the wrong or unreachable region. & Incorrect A2UI path; image under the wrong card. \\
Source grounding & A fact cannot be traced to a permitted source. & Fabricated value or URL; corrupted link. \\
Image policy & Images are missing, extra, duplicated, or misattributed. & Wrong candidate image; image in a non-image task. \\
\bottomrule
\end{tabularx}
\end{table*}

\subsection{Manual Audit Summary}
\label{app:manual-audit}
We assess evaluator reliability through a manual audit of 108 outputs: 18 tasks, each evaluated for Base and \methodname{} across JSON, A2UI, and HTML. Tasks are sampled from distinct tool calls, stratified by operation type, with two or three tasks per type and four image-bearing tasks. Sampling does not use evaluator outcomes.

The audit is conducted by three collaborators of this work, who voluntarily participate as annotators. All annotators hold master's degrees in computer science and are familiar with both HTML and the A2UI protocol. They independently annotate all outputs using a shared correctness rubric. The annotation interface presents the user request, tool results, reference semantic answer, and model output, with an additional rendered preview for HTML. Model identities, automatic scores, and previous audit decisions are hidden.

Annotators assess seven dimensions of each output: format validity, entity selection, ordering, factual correctness, derived computations, grounding and ownership, and image correctness. Each dimension is marked as correct, incorrect, or uncertain, with a not-applicable option where appropriate. Annotators also provide overall Semantic and Strict judgments using pass, fail, or uncertain, and may record supporting evidence or ambiguities in a free-text comment.

Judgments initially marked as \textit{Unsure} are reviewed through AI-assisted human adjudication. The AI assists in locating relevant evidence and clarifying the criteria, while each annotator makes and confirms their final judgments. The table below uses these final labels after resolving \textit{Unsure} judgments.

We report \textit{agreement}: an output counts as an agreement only when all three annotators and the evaluator assign the same overall judgment, either pass or fail. Agreement is computed separately for Semantic and Strict. The dimension-level annotations support the analysis of disagreements.

\begin{center}
\small
\begin{tabular}{lrrr}
\toprule
Format & Outputs & \shortstack{Sem\\agreement} & \shortstack{Strict\\agreement} \\
\midrule
JSON & 36 & 33/36 (91.7\%) & 33/36 (91.7\%) \\
A2UI & 36 & 35/36 (97.2\%) & 35/36 (97.2\%) \\
HTML & 36 & 34/36 (94.4\%) & 34/36 (94.4\%) \\
\midrule
Total & 108 & 102/108 (94.4\%) & 102/108 (94.4\%) \\
\bottomrule
\end{tabular}
\end{center}

The agreement reaches 102/108 (94.4\%) for both Sem and Strict after resolving \textit{Unsure} judgments. The six cases without agreement concern semantic interpretation rather than format validity. Five involve evaluator rejections of outputs judged correct during review, caused by equivalent dimension representations, nested author sets, and permutations of unordered dependency-neighbor sets. The remaining case combines an author-list extraction issue with ambiguity over source-link presentation: the output provides a correct clickable link, but the evaluator requires the full URL to appear as visible text. These cases highlight limitations in recognizing equivalent semantic representations and the need to clarify source-link presentation criteria. \rev{Broken down by system (54 audited outputs each), no false positives are observed (0/108), and the six disagreements are conservative false negatives split evenly between Base (3/54, 5.6\%) and \methodname{} (3/54, 5.6\%), leaving \methodname{}'s +27.8pp Strict lead unchanged (Auto 9.3\%$\rightarrow$37.0\%, 3-Expert 14.8\%$\rightarrow$42.6\%).}

\rev{\paragraph{Headless Chromium Browser Render-Health Audit.}
To verify objective rendering health beyond static HTML5 parsing, we render all 480 \benchmarkname{} and 70 \benchmarkname{}-Ext HTML outputs in headless Chromium at a standard desktop viewport (1280$\times$800) and check five criteria: non-empty visible render, active CSS styling, zero horizontal overflow ($\text{scrollWidth}\le\text{viewport}+4\text{px}$), readable font size ($\ge 11\text{px}$), and WCAG text-background contrast ($\ge 3.0$). Table~\ref{tab:chromium-health} shows that \methodname{} passes all five checks on 95.7\%--100.0\% of pages across both backbones and benchmarks (99.8\%--100.0\% overflow-free), outperforming the corresponding Base models (87.1\%--91.3\%).

\begin{table}[t]
\centering
\footnotesize
\setlength{\tabcolsep}{3.5pt}
\caption{\rev{Headless Chromium (1280$\times$800) render-health pass rates (\%) on HTML outputs across \benchmarkname{} (480 tasks) and \benchmarkname{}-Ext (70 tasks).}}
\label{tab:chromium-health}
\resizebox{\columnwidth}{!}{%
\begin{tabular}{lrrrr}
\toprule
\rev{Model (Dataset)} & \rev{CSS} & \rev{No-Ovf.} & \rev{Contr.} & \rev{All 5} \\
\midrule
\rev{Qwen3-14B Base (480)} & \rev{99.6} & \rev{100.0} & \rev{91.7} & \rev{91.3} \\
\rev{Qwen3-14B Hybrid (480)} & \rev{99.0} & \rev{100.0} & \rev{94.0} & \rev{92.9} \\
\rev{Qwen3-14B \methodname{} (480)} & \rev{98.3} & \rev{99.8} & \rev{99.0} & \rev{\textbf{97.1}} \\
\rev{GLM-4-9B \methodname{} (480)} & \rev{99.8} & \rev{100.0} & \rev{98.8} & \rev{\textbf{98.5}} \\
\midrule
\rev{Qwen3-14B Base (70)} & \rev{100.0} & \rev{98.6} & \rev{87.1} & \rev{87.1} \\
\rev{Qwen3-14B \methodname{} (70)} & \rev{100.0} & \rev{100.0} & \rev{95.7} & \rev{\textbf{95.7}} \\
\rev{GLM-4-9B Base (70)} & \rev{100.0} & \rev{100.0} & \rev{90.0} & \rev{90.0} \\
\rev{GLM-4-9B \methodname{} (70)} & \rev{100.0} & \rev{100.0} & \rev{100.0} & \rev{\textbf{100.0}} \\
\bottomrule
\end{tabular}}
\end{table}}

\subsection{Privileged Context Example}
\label{app:privileged-context}
Both formats use the same user message, containing the natural-language request and serialized tool result. The schematic below abbreviates the full system prompts, which specify semantic execution, source fidelity, conditional image rules, and format-specific output constraints:

{\footnotesize
\begin{verbatim}
System (A2UI):
  [instruction, A2UI contract, component catalog, 
   example, output protocol]
System (HTML):
  [instruction, HTML contract, output protocol]
User:
  [natural-language request]
  [serialized tool result]
\end{verbatim}
}

The student receives this ordinary prompt only. The frozen teacher receives the identical prompt followed by a training-only suffix containing the semantic answer $z^\star$. For example, a Crossref task adds:

{\footnotesize
\begin{verbatim}
[Training-only privileged information]
{
  "featured_doi": "10.4135/9781529772845.n1",
  "entities": [
    {"doi": "10.4135/9781529772845.n1",
     "citation_count": 0},
    {"doi": "10.1007/978-1-4842-6455-3_3",
     "citation_count": 0},
    {"doi": "10.4135/9781036221881.n1",
     "citation_count": 0}
  ]
}
\end{verbatim}
}

The semantic answer specifies what must be preserved---selected entities, required facts, ordering, derived values, and image ownership---but not a component tree, DOM, CSS, or any other UI target. It is absent from the student prompt and from inference; the teacher uses it only to score the student's rollouts during training.

\subsection{Token-Level Gain Analysis}
\label{app:gain-analysis}
Table~\ref{tab:gain-token} expands the token-region summary in Section~\ref{sec:gain-analysis}. The highest-$g_t$ share is computed over tokens pooled from the per-step Top-20 samples, whereas the all-token share is computed over the complete rollout corpus. Enrichment is the ratio of these shares. The direction columns count decreases and increases in teacher probability under privileged context.

Across 120 steps of \methodname{}, mean privileged gain is approximately 0.019, 3.81\% of tokens satisfy $g_t\geq 0.1$, and mean confidence $\times$ gain is 0.015 before the outer coefficient $\lambda=0.5$. Tokens in the pooled highest-$g_t$ sample occur 1.48 times more often in Strict failures than in passes, consistent with higher privileged gain on rollouts containing semantic errors. \rev{Table~\ref{tab:gain-correct-wrong} further decomposes localized semantic spans across 240 stratified formal training rollouts (205k tokens) by field type and correctness.}

\begin{table}[t]
\centering
\footnotesize
\setlength{\tabcolsep}{3.5pt}
\caption{\rev{Privileged gain $g_t$ and signed teacher shift $\Delta=\ell_t^{+}-\ell_t$ across correct vs.\ wrong semantic spans in 240 formal rollouts (205k tokens).}}
\label{tab:gain-correct-wrong}
\resizebox{\columnwidth}{!}{%
\begin{tabular}{lrrrr}
\toprule
\rev{Semantic Field} & \rev{Mean $g_t$} & \rev{Mean $\Delta$} & \rev{Supp.\ $\uparrow$} & \rev{Supp.\ $\downarrow$} \\
\midrule
\rev{Source (Correct)} & \rev{0.030} & \rev{+0.12} & \rev{12.4\%} & \rev{2.9\%} \\
\rev{Source (Wrong)} & \rev{\textbf{0.194}} & \rev{\textbf{$-$0.80}} & \rev{0.0\%} & \rev{\textbf{88.5\%}} \\
\rev{Derived (Correct)} & \rev{0.478} & \rev{\textbf{+2.21}} & \rev{\textbf{94.1\%}} & \rev{\textbf{0.0\%}} \\
\rev{Derived (Wrong)} & \rev{\textbf{0.514}} & \rev{\textbf{$-$1.03}} & \rev{22.0\%} & \rev{\textbf{76.8\%}} \\
\bottomrule
\end{tabular}}
\end{table}

\subsection{Structural Diversity Metrics}
\label{app:layout-diversity}

\paragraph{Evaluation Scope.}
We compare Base, Template SFT, Hybrid SFT, and \methodname{} on the same task IDs within each format: 474 jointly parseable A2UI outputs and all 480 HTML outputs. Outputs are not restricted to Strict passes. Each metric summarizes variation across tasks within a model's output set.

\paragraph{Distinct Skeletons.}
For each output $y_i$, we construct a deterministic structural signature $s_i$. HTML signatures encode tag types, nesting, and child order, ignoring visible text and attribute values. A2UI signatures traverse references from the rendering roots and encode component types and ordered explicit-list, child, and template references. Component identifiers, fact values, and binding-path strings are omitted; cycles and missing references receive a common marker. The number of distinct skeletons is
\begin{equation}
N_{\mathrm{skel}}=\left|\{s_i\}_{i=1}^{N}\right|.
\end{equation}
Different repeated-item counts or nesting patterns can therefore produce different skeletons.

\paragraph{Structural Families and Entropy.}
Families are predefined Boolean feature combinations. HTML uses nine indicators: the presence of tables, ordered or unordered lists, Grid, Flex, articles, a class name containing \textit{card}, images, asides, and headers. Grid and Flex are detected from display declarations in \textit{style} blocks. A2UI uses ten indicators: the presence of Text, Column, Row, List, Card, and Image components; template references; a reachable direct List-to-List reference; and maximum root-traversal depth at most three or at least six. Component-presence and reference counts include all defined components, whereas traversal depth and nested-list detection use the rendering roots.

Let $f_i$ be an output's Boolean signature and $p_k$ the fraction of outputs assigned to observed family $k$. We report
\begin{equation}
N_{\mathrm{fam}}=\left|\{f_i\}_{i=1}^{N}\right|,
\qquad
H_{\mathrm{fam}}=-\sum_k p_k\log_2 p_k.
\end{equation}
Entropy is measured in bits. It captures both family coverage and how evenly outputs are distributed across families.

\paragraph{Mean Pairwise Structural Distance.}
Each output is mapped to a structural feature vector $v_i$. HTML features comprise counts of 20 tag types (header, main, nav, section, article, aside, table, thead, tbody, tr, ul, ol, li, div, img, a, h1, h2, h3, and p), maximum nesting depth, the number of distinct tag types, total and distinct class-token counts, CSS opening-brace counts, and Grid/Flex declaration counts in \textit{style} blocks. A2UI features comprise counts of the six component types above; reference-edge counts for every source-type, target-type, and reference-kind combination; total defined components; maximum root-traversal depth; explicit-list and template reference counts; and shallow/deep counts for both \textit{path} and \textit{dataBinding} fields. A shallow path begins with a slash and contains no further slash; all other strings are counted as deep. Actual path strings and fact values are not compared.

Counts are transformed by $\log(1+c)$, while maximum depth is left untransformed. Within each format, we standardize features using the pooled mean $\mu_j$ and standard deviation $\sigma_j$ across the compared systems; zero standard deviations are replaced by one. For each model, we then average Euclidean distances over all unordered pairs of its outputs:
\begin{align}
\tilde v_{ij} &= (v_{ij}-\mu_j)/\sigma_j,\\
D &= \frac{2}{N(N-1)}\sum_{i<j}\|\tilde v_i-\tilde v_j\|_2.
\end{align}
This measures within-model structural spread.

\end{document}